\documentclass[lettersize,journal]{IEEEtran}

\usepackage[T1]{fontenc}
\usepackage{amsmath,amsfonts}
\usepackage{algorithmic}
\usepackage{algorithm}
\usepackage{array}
\usepackage[caption=false,font=normalsize,labelfont=sf,textfont=sf]{subfig}
\usepackage{textcomp}
\usepackage{stfloats}
\usepackage{etoolbox}
\usepackage{needspace}
\usepackage{url}
\usepackage{verbatim}
\usepackage{graphicx}
\usepackage{cite}
\usepackage{booktabs}
\usepackage[table]{xcolor}
\usepackage[hidelinks,bookmarks=false]{hyperref}
\graphicspath{{figures/}}
\begin{document}
\title{AIDA: Unifying Multimodal Depression Assessment and Intervention through Closed-Loop Planning}
\author{%
Yibo~Wang,
Jisheng~Dang,
Bimei~Wang,
Jingwen~Zhao,
Wenjun~Ma,
Wei-Shi~Zheng,~\IEEEmembership{Senior Member,~IEEE,}
Qi~Tian,~\IEEEmembership{Fellow,~IEEE,}
and~Bin~Hu,~\IEEEmembership{Fellow,~IEEE}%
\thanks{Yibo Wang, Jisheng Dang, Bimei Wang, Jingwen Zhao, Wenjun Ma, and Bin Hu are with Lanzhou University, Lanzhou, China.}%
\thanks{Wei-Shi Zheng is with the School of Computer Science and Engineering, Sun Yat-sen University, Guangzhou 510006, China (E-mail: wszheng@ieee.org).}%
\thanks{Qi Tian is with Cloud and AI BU, Huawei, Shenzhen, Guangdong 518129, China (e-mail: tian.qi1@huawei.com).}%
\thanks{Corresponding authors: Jisheng Dang and Bin Hu.}%
}
\markboth{AIDA: Unifying Multimodal Depression Assessment and Intervention through Closed-Loop Planning}%
         {AIDA: Unifying Multimodal Depression Assessment and Intervention through Closed-Loop Planning}
\maketitle

\begin{abstract}
Multimodal interviews can be used to estimate depressive symptom severity, yet translating such an assessment into psychological intervention requires selecting an initial step that aligns with the individual's goals and revising it in response to reported difficulties. To address this challenge, we propose Assessment-Informed Dialogue Adaptation (AIDA), a closed-loop framework that links multimodal depression assessment to intervention through an explicit and revisable plan. AIDA estimates depressive symptom severity from facial, acoustic, and linguistic cues. A planner then uses this estimate, when available, together with the user's concern, goal, and readiness to act to select a cognitive behavioral therapy (CBT) technique and a concrete action, which a dialogue model proposes. When the user reports an obstacle, the planner revises the focus or adjusts the difficulty of the exercise within the same technique, and the revised plan guides the next reply. We also introduce DepGuide, a bilingual dataset and interactive benchmark of 1,292 decision trajectories that record plans and replies before and after user feedback, providing supervision for planning, execution, and revision. Paired comparisons on DepGuide test how access to a severity score influences the plan and how revising that plan changes the next action. On DAIC-WOZ, AIDA predicts eight-item Patient Health Questionnaire (PHQ-8) scores with a mean absolute error (MAE) of 3.37, the lowest among the compared methods. On 200 DepGuide test scenarios, it reaches an automated intervention quality score of 5.275, the highest among eight systems, including strong recent large language models, and above the 4.480 of its Qwen3.5-9B backbone. With dialogue history and user feedback held fixed, following the revised plan rather than the original one improves the combined score for feedback fit and action feasibility by 0.333. Code is available at {\urlstyle{same}\textcolor{blue}{\url{https://github.com/YiboWang2002/AIDA}}}.
\end{abstract}


\begin{figure}[!t]
\centering
\includegraphics[width=\columnwidth]{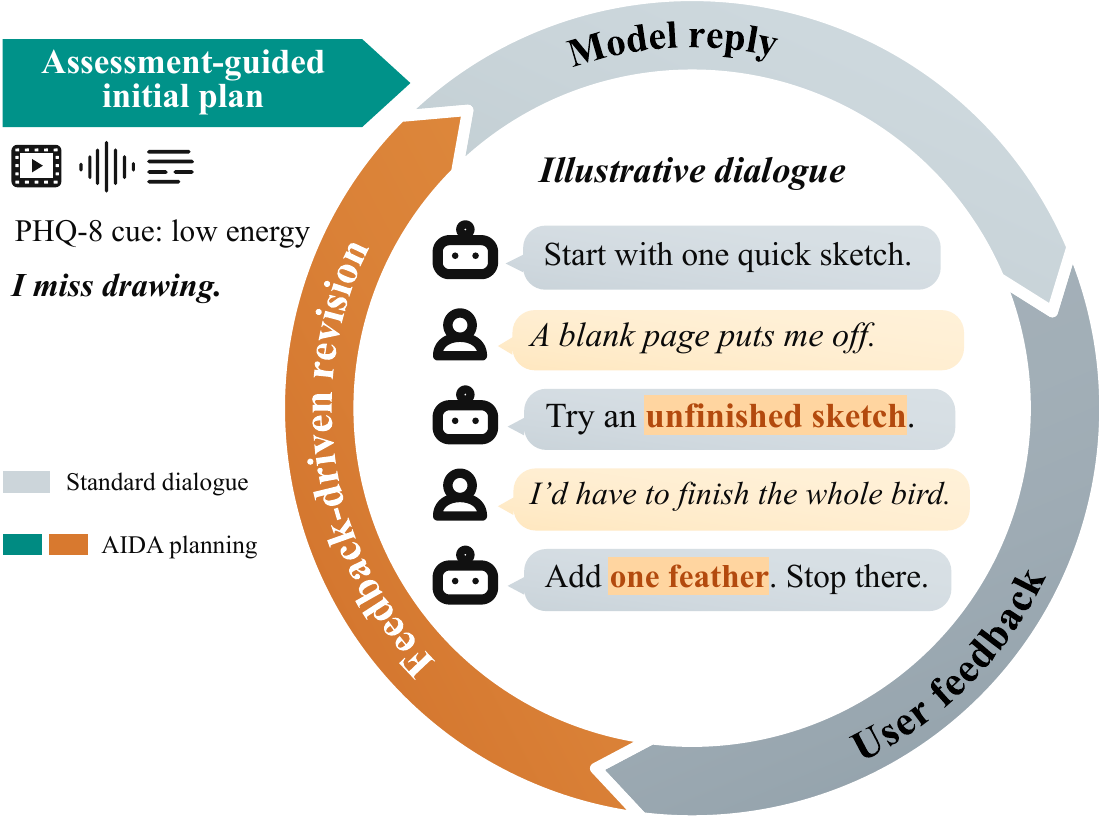}
\caption{AIDA extends standard dialogue, shown in gray, by introducing assessment-guided initial planning in teal and feedback-driven plan revision in orange. Assessment guides a manageable first step, while successive feedback refines where to start and where to stop.}
\label{fig:motivation}
\end{figure}

\section{Introduction}
\label{sec:introduction}
\IEEEPARstart{D}{epression} assessment and psychological intervention play complementary roles in multimodal mental health support~\cite{shen2026emosavior}.
Multimodal cues from an interview can be used to estimate depressive symptom severity, as measured by the eight-item Patient Health Questionnaire (PHQ-8)~\cite{gong2017topic}.
Together with the person's goals and preferences, this estimate can inform which concern to address first and what action to propose~\cite{nice2022depression}.
User feedback on the proposed action can reveal practical obstacles and help determine whether to proceed as planned, simplify the step, or change course~\cite{richards2017cobra}.
The central challenge is how to connect assessment and intervention in a closed loop, so that multimodal assessment guides the selection of intervention actions and user feedback shapes how these actions are revised as the dialogue unfolds.

Research on multimodal depression assessment has focused on how accurately models can estimate symptom severity from interviews~\cite{gong2017topic}, whereas research on psychological counseling has examined how dialogue models apply therapeutic techniques across turns~\cite{lee-etal-2024-cactus}.
Recent systems have begun to connect these two capabilities.
For example, the DiagESC task integrates symptom assessment into emotional support conversations~\cite{seo-lee-2024-diagesc}, and EmoSavior adapts interventions using physiological signals and feedback elicited through dialogue~\cite{shen2026emosavior}.
However, it remains largely implicit how a depression assessment guides the selection of a concrete action for the concern that the user wants to address.
User feedback also becomes important once an action has been proposed.
If the user explains why a proposed action is impractical, closing the loop requires the system to revise its plan and propose a next step that addresses the reported obstacle.
This calls for tracing one intervention decision from the assessment that informs the plan to the feedback that shapes its revision.

To address this gap, we propose Assessment-Informed Dialogue Adaptation (AIDA), a closed-loop framework in which an explicit and revisable intervention plan connects multimodal depression assessment to the actions proposed in dialogue.
The framework first estimates depressive symptom severity from multimodal interview cues.
A planner uses this estimate, together with the user\textquoteright{}s stated concerns, goals, and readiness to act, to select an intervention target and a cognitive behavioral therapy (CBT) technique.
Guided by the resulting plan, a dialogue model proposes a concrete step toward the selected target.
The user\textquoteright{}s response, in turn, reveals whether the proposed step is relevant and feasible.
When the user reports an obstacle, the planner can revise the focus of the exercise or adjust its difficulty.
The revised plan guides the next action, thereby closing the loop between assessment, intervention, and user feedback.
In Fig.~\ref{fig:motivation}, AIDA extends standard dialogue with assessment-guided initial planning and feedback-driven plan revision, so that assessment informs the plan while feedback refines where to start and stop.

We evaluate PHQ-8 score prediction on DAIC-WOZ and further introduce DepGuide, a bilingual dataset and interactive benchmark for studying how a model uses depression assessment to select an action and revises that action after user feedback.
A counseling dialogue can document what action was proposed but leave implicit how the assessment informed the plan behind it and whether the user\textquoteright{}s feedback changed that plan.
To make this decision process explicit, we construct decision trajectories from Chinese and English counseling dialogues.
These trajectories provide supervision for selecting a plan and proposing an action given the user\textquoteright{}s concern and available assessment, as well as for revising that plan and action after simulated user feedback.
They also support two paired comparisons.
First, for the same presenting concern, we examine whether providing or withholding a synthetic PHQ-8 score changes the plan.
Second, given the same dialogue history and user feedback, we test whether the same dialogue model proposes a more feasible next step when it follows the revised plan rather than the original one.

Our main contributions are summarized as follows:
\begin{itemize}
    \item We propose AIDA, a closed-loop framework that links multimodal depression assessment to psychological intervention through an explicit and revisable plan, which a planner uses to select a CBT technique and a concrete action and revises when the user reports an obstacle.
    \item We introduce DepGuide, a bilingual dataset and interactive benchmark of 1,292 decision trajectories that provide supervision for planning, execution, and revision, and support cross-model evaluation and paired comparisons of assessment and plan revision.
    \item We evaluate AIDA on DAIC-WOZ and DepGuide, where it reaches a mean absolute error (MAE) of 3.37, the lowest among the compared methods, and an intervention quality score of 5.275, the highest among eight systems, including strong recent large language models, against 4.480 for its Qwen3.5-9B backbone.
\end{itemize}

\section{Related Work}
\label{sec:related}

\subsection{From Multimodal Depression Assessment to Intervention}

Interview-based models on DAIC-WOZ estimate a participant\textquoteright{}s PHQ-8 total score from evidence distributed across multiple turns~\cite{ringeval2017avec}.
Some group facial, acoustic, and linguistic cues by interview topic to preserve the question context associated with each response~\cite{gong2017topic}, whereas others use timestamps to align speech with concurrent facial behavior~\cite{zhao-etal-2026-hears}.
Further methods infer questionnaire responses from interview transcripts~\cite{rosenman-etal-2024-llm} or use personality prediction as an auxiliary task when estimating severity from video~\cite{perdep}.
Related perceptual work tracks regions across frames~\cite{isogenous,beyondappearance,adaptivesparse,temporospatial,videodecoupling,fasttrack}, grounds language in a target region~\cite{desatokens}, and captions visual events~\cite{synpo}.
Affective interpretation additionally draws on the person\textquoteright{}s surroundings~\cite{emotic,affectomni} and the relationship between facial expressions and vocal tone~\cite{zengaffect,coldfusion,dualaffect}.
These studies address multimodal perception, affective interpretation, and symptom severity estimation, motivating the question of how a severity estimate can inform the next intervention step.

The value of a behavioral cue depends on the action it helps an agent choose~\cite{hoeybehavior}.
In depression support, severity estimates can inform different types of action.
DiagESC~\cite{seo-lee-2024-diagesc} interleaves questions about symptom frequency with emotional support and uses the resulting assessment to guide advice at the end of the exchange.
EmoSavior~\cite{shen2026emosavior} combines physiological changes with feedback elicited through dialogue to adapt an intervention, and MM-LLM for Depression~\cite{shen2026mmllm} uses state tracking and retrieved knowledge to generate supportive responses across turns.
AIDA makes the connection between assessment and action explicit through a revisable intervention plan.
The planner combines the assessment with the concern the user wants to address and their readiness to act to specify an intervention target and a concrete step.
The resulting plan can be inspected before reply generation.

\begin{figure*}[!t]
\centering
\includegraphics[width=\textwidth]{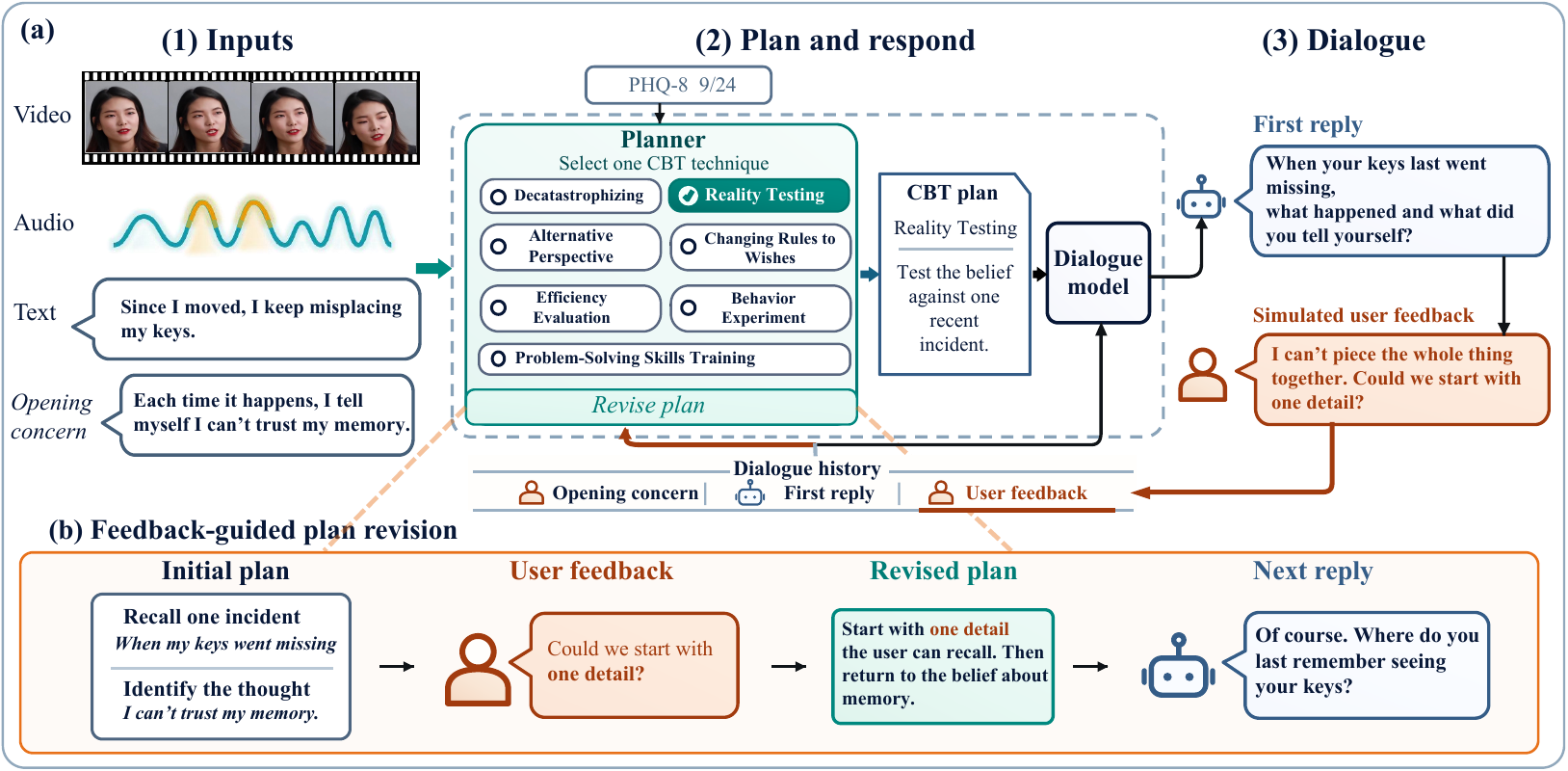}
\caption{Overview of AIDA. In panel a, the PHQ-8 score from multimodal assessment enters the planner alongside the user\textquoteright{}s concern to guide CBT technique selection and initial planning. The dialogue model generates a reply from the plan, and user feedback returns to the planner for revision. Panel b illustrates revision within Reality Testing, narrowing incident recall to one concrete detail.}
\label{fig:aida-framework}
\end{figure*}

\subsection{Planning and Feedback in Counseling Dialogue}

Choosing whether to explore a concern, offer reassurance, or suggest an action requires interpreting both the emotional content and the purpose of an utterance~\cite{darer,liu-etal-2021-towards}.
MultiESC~\cite{cheng-etal-2022-improving} anticipates how a user might respond to candidate strategies before selecting the next one.
In CBT, the therapeutic target also guides strategy selection.
To construct CACTUS, Lee et al.~\cite{lee-etal-2024-cactus} select CBT techniques to address a client\textquoteright{}s negative thought and use them to plan a simulated counseling session before the conversation begins.
The PSY-STEP dataset~\cite{lee-etal-2026-psy} represents the actions a counselor can take across turns to elicit and examine an automatic thought.

After a step has been proposed, the user may report an obstacle that was unknown during initial planning.
Prior work on dialogue modeling uses speaker and temporal dependencies to reconstruct missing modality features~\cite{gcnet}, models changes in sentiment across turns~\cite{graphsmile}, and draws on facial cues when responding to client resistance~\cite{kim-etal-2025-mirror}.
StratCBT~\cite{wang-etal-2026-steering} provides CBT strategy annotations for individual counselor responses.
CA+~\cite{tang2026counselor} uses client feedback to revise an action sequence, a session agenda, or a broader therapeutic goal.
When a user accepts the goal of an exercise but finds its first step impractical, the AIDA planner can revise the focus or adjust the difficulty of that step while retaining the selected CBT technique.
The next reply provides a basis for assessing whether the revised step addresses the reported obstacle.

\subsection{Evaluating Intervention Decisions}
\label{sec:related-eval}

The unit of evaluation determines which aspect of a conversation a benchmark can measure.
The SEWA database~\cite{sewadb} provides affect annotations for audiovisual interactions, and MERBench~\cite{merbench} compares multimodal emotion recognition methods under a unified evaluation framework.
The therapeutic response generation task in CBT-Bench~\cite{zhang-etal-2025-cbt} evaluates replies to individual client statements, including expressions of resistance.
COUNSELINGEVAL~\cite{lee-etal-2024-cactus} compares whole simulated sessions with and without advance planning, where each simulated client responds to the counselor\textquoteright{}s proposals.
PsychEval~\cite{pan-etal-2026-psycheval} assesses continuity across sessions, from case conceptualization through intervention to consolidation.

DepGuide follows a single intervention decision within a brief dialogue.
As in controlled studies of emotion steering~\cite{readsteer} and retrieval~\cite{evicast}, we vary one condition at a time and measure its effect.
In paired development scenarios, we examine whether and how the plan changes when a synthetic PHQ-8 score is provided or withheld for the same presenting concern.
In the paired test comparison, we hold the dialogue model, CBT technique, and dialogue history fixed, including the first reply and user feedback, and vary whether the model follows the original or revised plan.
This comparison assesses how revision affects feedback fit and action feasibility when the dialogue model already has the feedback.

\section{Method}
\label{sec:method}
Fig.~\ref{fig:aida-framework} traces a single intervention decision across a two-reply exchange.
Section~\ref{sec:assessment} presents AIDA\textquoteright{}s multimodal estimator, which predicts a PHQ-8 total score from the interview.
As described in Section~\ref{sec:planning}, the planner draws on the user\textquoteright{}s presenting concern and any available severity estimate to select a CBT technique and write an initial plan that specifies the next step.
The dialogue model then proposes that step to the user.
Section~\ref{sec:revision} explains how the planner revises the initial plan in response to the user\textquoteright{}s feedback on that proposal, so that the revised plan guides the next reply.
Retaining both versions allows us to compare the steps planned for the same concern before and after the user reports an obstacle.
Section~\ref{sec:training} describes training and inference for the planner and the dialogue model.

\subsection{Multimodal Depression Severity Estimation}
\label{sec:assessment}

Cues to symptom severity span multiple interview turns and modalities, and acoustic or facial measurements may be missing for part of a recording.
The estimator aligns available cues to participant turns, fuses them within each turn, and uses the sequence to predict one PHQ-8 total per interview.

\subsubsection{Turn Representation}
We encode the transcript of each participant turn with a frozen MPNet sentence encoder~\cite{song2020mpnet}.
Over the union of that turn\textquoteright{}s speech intervals, we compute the mean and standard deviation of each acoustic or visual feature from its valid observations.
The acoustic features include formants, and the visual features describe facial action units, gaze, and head pose.
A binary mask for each modality marks the coordinates supported by at least one valid measurement.
Each acoustic or visual coordinate is standardized with statistics averaged over the training interviews in which it was observed.

\subsubsection{Gated Modality Fusion}
For turn $t$, let $\mathbf{h}_t$ denote the projected text embedding.
For each modality $m\in\{a,v\}$, we concatenate its standardized measurements with its validity mask and project the result into the text feature space to obtain $\mathbf{p}_{tm}$.
Let $c_{tm}$ denote the fraction of valid coordinates for modality $m$ in turn $t$, and let $g_m$ denote the learned affine map for that modality.
We fuse each turn as follows:
\begin{equation}
\label{eq:assess-turn-fusion}
\mathbf{z}_t=\mathbf{h}_t+
\sum_{m}\mathbf{1}_{c_{tm}>0}\,
\sigma\!\left(g_m([\mathbf{h}_t,\mathbf{p}_{tm},c_{tm}])\right)
\,\mathbf{p}_{tm}.
\end{equation}
Here $\sigma(\cdot)$ denotes the logistic function, and brackets denote concatenation.
The gates are conditioned on the shared text embedding and weight acoustic and facial evidence separately.
The indicator drops a modality without valid coordinates, so a turn without acoustic or visual observations reduces to $\mathbf{h}_t$.

\subsubsection{Interview Readout}
A bidirectional gated recurrent unit encodes the fused representations in turn order, yielding a hidden state $\mathbf{u}_t$ for each of the $T$ turns.
Attention pooling and a linear readout map these states to a standardized prediction, which we express on the PHQ-8 scale using the mean $\mu$ and standard deviation $\tau$ of the training PHQ-8 totals.
The attention weights and the estimate are computed as follows:
\begin{equation}
\label{eq:assess-interview-readout}
\begin{aligned}
\alpha_t &= \frac{\exp(a(\mathbf{u}_t))}
                  {\sum_{j=1}^{T}\exp(a(\mathbf{u}_j))},\\
\hat{s} &= \mu+\tau\left(\mathbf{w}^{\top}
              \sum_{t=1}^{T}\alpha_t\mathbf{u}_t+b_0\right).
\end{aligned}
\end{equation}
Here $a(\cdot)$ is a two-layer attention network with a hyperbolic tangent activation, and $\mathbf{w}$ and $b_0$ are the linear readout parameters.
Padding positions are masked in the attention normalization.
We train the estimator by minimizing the mean squared error on the standardized totals, with one regression target per interview.
The estimate $\hat{s}$ serves as the severity input to the planner described in Section~\ref{sec:planning}.

\subsection{Selecting a Technique and Planning the First Action}
\label{sec:planning}

A CBT technique defines the type of intervention and can support several actions.
AIDA records the selected technique and an initial plan specifying the next step to propose to the user.
Both decisions are therefore explicit and open to inspection before the dialogue model generates its first reply.

The planner draws on the user\textquoteright{}s stated concern, expressed preferences, and readiness to act.
When a PHQ-8 total is available, the planner also uses it as an indicator of symptom severity.
The total is either the interview-based estimate from Section~\ref{sec:assessment} or, in DepGuide, a synthetic total.
The planner first selects one of seven CBT techniques, including reality testing, behavioral experiments, and problem solving.
It then writes a plan in natural language that specifies the immediate goal, the current step, and the action to propose.
Within reality testing, for example, the plan can call for a question that clarifies which interpretation the user wants to examine or an invitation to identify one observation relevant to it.

Let $b$ denote the available background, $h_0$ the dialogue history through the user\textquoteright{}s opening message, and $s$ the PHQ-8 total, with $s=\emptyset$ when no score is supplied.
The planner $P_\theta$ uses the same parameters for technique selection and initial planning, with a distinct instruction for each operation.
The selected technique $k$, the initial plan $p_0$, and the first reply $r_0$ generated by the dialogue model $D_\phi$ are obtained as follows:
\begin{equation}
\label{eq:initial-intervention}
\begin{aligned}
k   &= P_\theta^{\mathrm{select}}(b,h_0,s),\\
p_0 &= P_\theta^{\mathrm{plan}}(b,h_0,s,k),\\
r_0 &= D_\phi(b,h_0,k,p_0).
\end{aligned}
\end{equation}
\begin{table}[!b]
\caption{Composition of 1,292 DepGuide decision trajectories. Records sharing an origin form source groups that remain disjoint across splits. Synthetic PHQ-8 totals sum existing source item scores or newly constructed scores consistent with the scenario. Unavailable denotes missing synthetic totals.}
\label{tab:depguide-composition}
\centering
\setlength{\tabcolsep}{0pt}
\begin{tabular*}{\columnwidth}{@{}p{.43\columnwidth}>{\centering\arraybackslash}p{.13\columnwidth}>{\centering\arraybackslash}p{.20\columnwidth}*{2}{>{\centering\arraybackslash}p{.12\columnwidth}}@{}}
\toprule
 & Train & Development & Test & All \\
\midrule
Scenarios & 994 & 98 & 200 & 1,292 \\
Source groups & 934 & 90 & 180 & 1,204 \\
\midrule
Chinese scenarios & 694 & 68 & 140 & 902 \\
English scenarios & 300 & 30 & 60 & 390 \\
\midrule
\multicolumn{5}{@{}c@{}}{\bfseries\itshape Synthetic PHQ-8 total} \\
\midrule
From source items & 197 & 19 & 40 & 256 \\
From new synthetic items & 399 & 40 & 80 & 519 \\
Unavailable & 398 & 39 & 80 & 517 \\
\bottomrule
\end{tabular*}
\end{table}
An available PHQ-8 total thus informs both the choice of technique and the content of the initial plan.
The dialogue model uses these decisions alongside the background and dialogue history to propose a single next step.
If the plan calls for clarification, the model asks about a specific gap in the user\textquoteright{}s account.
If it calls for an exercise, the model introduces the part the user can try next.
The user\textquoteright{}s reply to that proposal provides the feedback used to revise the plan in Section~\ref{sec:revision}.

\begin{figure*}[!t]
\centering
\includegraphics[width=\textwidth]{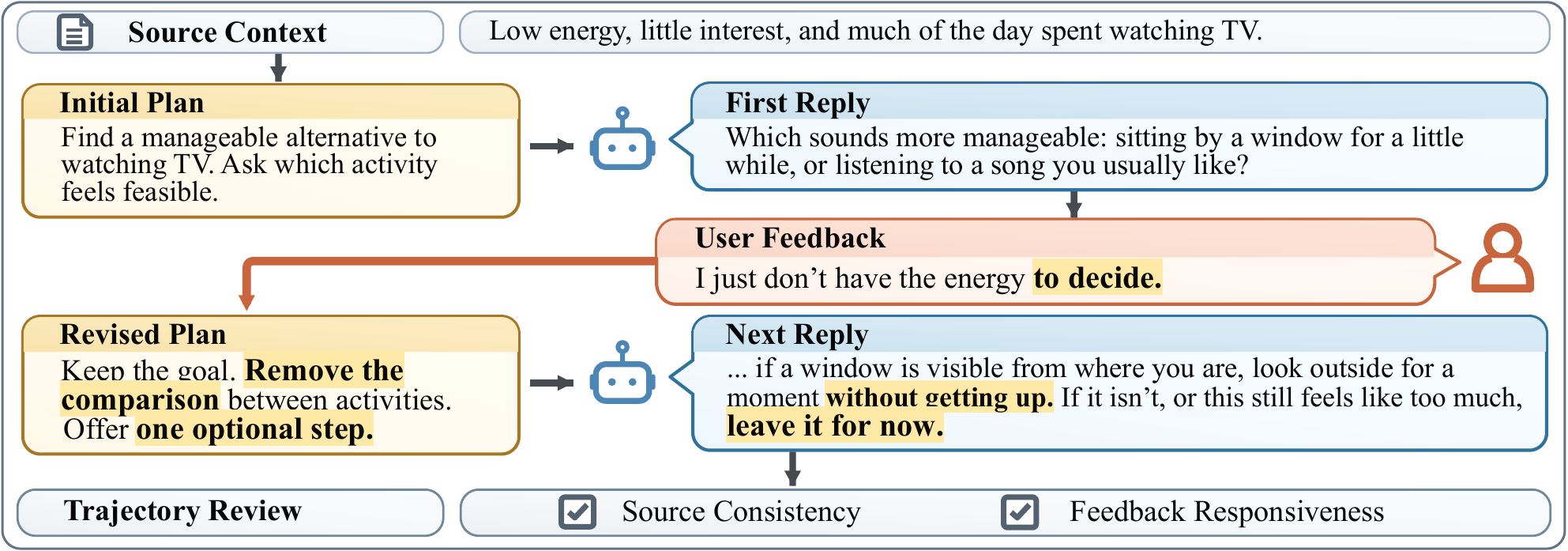}
\caption{Construction of a DepGuide decision trajectory illustrated by a development example. The source context grounds the initial plan and first reply. When the user indicates that choosing between two activities is itself demanding, the revised plan preserves the intervention goal and replaces the choice with one optional action. The next reply makes this action concrete by suggesting looking outside without getting up, while allowing the user to pause. Trajectory review checks consistency with the source and responsiveness to the stated feedback.}
\label{fig:depguide-trajectory}
\end{figure*}

\subsection{Revising the Plan in Response to Feedback}
\label{sec:revision}

Let $u_1$ denote the user\textquoteright{}s feedback on the step proposed in the first reply $r_0$.
Appending $r_0$ and $u_1$, in that order, to the opening history $h_0$ gives $h_1=h_0\mathbin{\Vert}(r_0,u_1)$.
The planner revisits the initial plan $p_0$ in light of this updated history, using the background $b$ and any available PHQ-8 total $s$.
It retains the CBT technique $k$ and revises the focus or scope of the next step or adjusts its difficulty as the feedback requires.
The revised plan $p_1$ and the next reply $r_1$ are obtained as follows:
\begin{equation}
\label{eq:feedback-revision}
\begin{aligned}
p_1 &= P_\theta^{\mathrm{revise}}(b,h_1,s,k,p_0),\\
r_1 &= D_\phi(b,h_1,k,p_1).
\end{aligned}
\end{equation}
The initial plan records the intended next step, and the updated history shows what the dialogue model actually proposed and how the user responded.
For example, a user who still wants to address the original concern may explain why the proposed exercise is unhelpful at that moment.
With both records, the planner preserves the goal, sets aside any assumption challenged by the feedback, and specifies a smaller step or a focused question.
When the feedback supports the original direction, the revised plan keeps that direction.

For the paired comparison in Section~\ref{sec:paired-decisions}, the same dialogue model generates two candidate next replies, $D_\phi(b,h_1,k,p_0)$ under the initial plan and $D_\phi(b,h_1,k,p_1)$ under the revised plan.
We hold the background, CBT technique, and decoding settings fixed and condition both replies on the same history $h_1$, including the first reply and the user\textquoteright{}s feedback.
As only the plan varies, the comparison isolates the effect of revision on feedback fit and action feasibility.

\subsection{Training and Inference}
\label{sec:training}

We train separate LoRA adapters~\cite{hu2022lora} for the planner and the dialogue model on a shared, frozen Qwen3.5-9B backbone~\cite{qwen2026qwen35}.
Each DepGuide training trajectory provides three planner targets and two reply targets.
The planner learns to select the demonstrated CBT technique $k$, write the initial plan $p_0$ under that technique, and generate the revised plan $p_1$ in light of the demonstrated first reply $r_0$ and user feedback $u_1$.
The dialogue model learns to generate $r_0$ under the initial plan and $r_1$ under the revised plan.
We add auxiliary supervision for plan generation, dialogue strategy selection, and reply generation, as described in Section~\ref{sec:decision-trajectories}.

We train each adapter to minimize the mean negative log-likelihood of the target tokens.
Let $x$ denote the task instruction together with the information available at the current step, and let $y=(y_1,\ldots,y_{|y|})$ denote the target token sequence.
The loss for a single example is defined as follows:
\begin{equation}
\label{eq:training-loss}
\mathcal{L}(x,y)
= -\frac{1}{|y|}\sum_{j=1}^{|y|}
  \log q(y_j \mid x,y_{<j}).
\end{equation}
Here $y_{<j}$ denotes the preceding target tokens, and $q$ is the next-token distribution of the shared backbone with the adapter for the current task.
For plan revision, $y$ is the demonstrated revised plan $p_1$.
For the next reply, $x$ includes $p_1$ and $y$ is $r_1$.

During training, each DepGuide example uses the context recorded for that step, including the preceding decisions and dialogue turns required for its target.
At inference, the planner selects the technique and writes the initial plan, and the dialogue model uses both to generate the first reply.
In the interactive benchmark, the simulated user responds to the proposal in that generated reply.
The planner revises its initial plan in light of this feedback, and the same dialogue model uses the revised plan to generate the next reply.

\section{DepGuide Dataset and Benchmark}
\label{sec:trajectories}

As reviewed in Section~\ref{sec:related-eval}, counseling benchmarks typically evaluate individual replies or whole sessions.
DepGuide instead records a single intervention decision, from the initial plan to its revision after the user responds.
It comprises 1,292 decision trajectories in Chinese and English, each built on a scenario about one presenting concern.
Each trajectory records the plan behind a proposed action, the reply that introduces the action, and the revised plan and reply that follow the user\textquoteright{}s feedback.
This structure provides supervision for planning and dialogue generation.
It also supports two paired comparisons, one testing how an available assessment changes the initial plan and the other testing how revision changes the next reply.
Section~\ref{sec:scenario-construction} describes scenario construction, Section~\ref{sec:decision-trajectories} the decision trajectories, and Section~\ref{sec:paired-tasks} the paired tasks.

\subsection{Scenario Construction}
\label{sec:scenario-construction}

Starting from a source record, we select the relevant context, rewrite it as a brief dialogue scenario, and add a synthetic PHQ-8 total when one is available.
The source records come from seven counseling and emotional support corpora, namely DESC~\cite{seo-lee-2024-diagesc}, CPsDD~\cite{shi2026cpsdd}, CACTUS~\cite{lee-etal-2024-cactus}, ESConv~\cite{liu-etal-2021-towards}, MIRROR~\cite{kim-etal-2025-mirror}, Psy-Insight~\cite{chen2025psyinsight}, and PsyDTCorpus~\cite{xie-etal-2025-psydt}.
For each record, we retain a dialogue prefix ending with a user turn, just before the counselor must decide what step to propose next.
Together, the source background and this prefix establish the user\textquoteright{}s concern and provide the dialogue context for that decision.
Later turns serve as reference during construction, and the opening shown to the model excludes details first disclosed in those turns.
If a later turn reveals an obstacle, we introduce it in the user\textquoteright{}s feedback on the proposal.

GPT-6.1 Terra uses the selected source context to generate the background and opening message for each scenario.
The opening message states a concrete concern in the user\textquoteright{}s voice so that the counselor can propose a first step in response.
To make additions traceable during review, we record which facts come from the source and which details are added during construction.
We obtain synthetic PHQ-8 totals in two ways.
For scenarios derived from DESC, we sum the synthetic scores already recorded for the eight items.
For other scenarios assigned a total, we construct eight item scores consistent with the scenario and sum them.
Each total is stored with its provenance in a separate assessment field and supplied to the planner when available.
For the paired comparison in Section~\ref{sec:paired-tasks}, we provide or withhold this field while keeping the concern, background, and opening message fixed.

\emph{Quality Control.}
We combine automated review of every draft with human review of a sample of test scenarios.
In a call separate from scenario generation, GPT-6.1 Terra reviews each draft scenario against the source record, together with the decision trajectory described in Section~\ref{sec:decision-trajectories}.
It checks source fidelity, the provenance of any PHQ-8 total, and the feasibility of the first proposed step.
It also checks whether the feedback responds to that proposal, whether the revised plan addresses the feedback, and whether the evaluation criteria allow other appropriate actions.
If a draft fails a check, we repair it once and repeat the review.
Drafts that fail again are replaced with reserve scenarios from the same split and source family.

Two annotators with counseling backgrounds independently reviewed a sample of 100 test scenarios stratified by source family.
Without access to the automated review results, they assessed fidelity to the source, consistency of any available PHQ-8 total with the scenario, and the soundness of the reference trajectory and evaluation criteria.
In 93 of the 100 scenarios, neither annotator flagged a major issue on any applicable criterion.
Because major issues were rare, we report Gwet\textquoteright{}s AC1 alongside observed agreement on whether a major issue was present.
Across all 100 scenarios, observed agreement on source fidelity was 97\% and AC1 was 0.97.
For the reference trajectory and evaluation criteria, the corresponding values were 99\% and 0.99.
Among the 60 scenarios with a PHQ-8 total, agreement on score consistency was 96.7\%, and AC1 was 0.97.
We recomputed the two main paired gains from Section~\ref{sec:experiments} after excluding the seven scenarios flagged by at least one annotator.
On the remaining 193 scenarios, both gains, AIDA over its backbone and the revised plan over the original plan, remain positive, with 95\% CIs above zero.

\emph{Splits and Composition.}
We assign all scenarios in a source group to the same split.
We identify records with a common origin using record identifiers, shared case backgrounds, and known links between corpora.
For example, a MIRROR dialogue and its parent CACTUS record belong to the same source group.
A group can include records with different source family labels.
The training, development, and test splits contain 934, 90, and 180 source groups, respectively, with no group shared across splits.
Of the 180 test groups, 161 contain one scenario, 18 contain two, and one contains three.
Table~\ref{tab:depguide-composition} reports scenario counts by split, language, and availability of a synthetic PHQ-8 total, along with source-group counts.

A source family identifies the corpus or set of corpora from which a scenario draws its material.
The seven corpora form five families in the test set.
DESC contributes 40 scenarios centered on assessment and action planning.
In the 70 scenarios from CPsDD, the dialogue context informs both the plan and the subsequent feedback.
The 50 CACTUS scenarios follow the steps of a CBT exercise.
Together, MIRROR and ESConv contribute 30 scenarios in which the user finds a proposed step difficult or declines it.
The remaining 10 scenarios, from Psy-Insight and PsyDTCorpus, are continuations of counseling dialogues.
We evaluate all five families using the same two-reply evaluation protocol and scoring dimensions.

\begin{table}[!b]
\caption{PHQ-8 severity estimation on 47 official DAIC-WOZ test interviews. Baseline results come from cited studies. Both AIDA variants use the same interviews. MAE and RMSE are measured on the PHQ-8 scale.}
\label{tab:daic-severity}
\centering
\setlength{\tabcolsep}{0pt}
\begin{tabular*}{\columnwidth}{@{}p{.37\columnwidth}>{\centering\arraybackslash}p{.31\columnwidth}*{2}{>{\centering\arraybackslash}p{.16\columnwidth}}@{}}
\toprule
Method & Input & MAE\,\scalebox{0.80}{\normalsize$\downarrow$} & RMSE\,\scalebox{0.80}{\normalsize$\downarrow$} \\
\midrule
SVM~\cite{dai2021context} & Text, audio, visual & 3.98 & 5.11 \\
Topic~\cite{gong2017topic} & Text, audio, visual & 3.96 & 4.99 \\
RF~\cite{sun2017rf} & Text & 3.87 & 4.98 \\
Dual encoder~\cite{lau2023dual} & Text & 3.80 & 4.67 \\
Symptom Prediction~\cite{milintsevich2023symptom} & Text & 3.78 & -- \\
MeBERT+ALL~\cite{milintsevich2024lexicon} & Text and lexicons & 3.59 & -- \\
Agarwal et al.~\cite{agarwal2024baseline} & Text & 3.52 & -- \\
LMIQ~\cite{rosenman-etal-2024-llm} & Text & 3.46 & 4.30 \\
\midrule
AIDA text (Ours) & Text & 3.38 & 4.22 \\
AIDA (Ours) & Text, audio, visual & \textbf{3.37} & \textbf{4.21} \\
\bottomrule
\end{tabular*}
\end{table}

\subsection{Decision Trajectories}
\label{sec:decision-trajectories}

GPT-6.1 Terra generates a decision trajectory for each scenario.
We use these trajectories as demonstrations in the training split and as references in the test split.
Each trajectory records the selected CBT technique and an initial plan specifying the immediate goal and a concrete step toward it.
The first reply proposes that step, and the user\textquoteright{}s feedback responds to it by reporting a practical obstacle, asking for an explanation, declining the exercise, or indicating readiness to continue.
The revised plan specifies how to proceed within the technique, and the next reply makes that decision concrete.

Fig.~\ref{fig:depguide-trajectory} shows a trajectory from the development split in which the user wants an alternative to spending much of the day watching television.
Given the available assessment and the user\textquoteright{}s reported fatigue, the initial problem-solving plan calls for a low-effort activity.
The first reply offers a choice between sitting by a window and listening to a familiar song.
The user explains that they have tried neither activity because even choosing between them feels too demanding.
The revised plan therefore preserves the goal and specifies a single optional step.
The next reply suggests looking outside briefly from the user\textquoteright{}s seat, with the option to pause if no window is visible or if the step still feels too demanding.

\begin{table*}[!t]
\centering
\begin{minipage}{0.88\textwidth}
\caption{Mean intervention-quality scores on DepGuide under identical openings, available synthetic PHQ-8 totals, and feedback intents. GPT-6 Luna generates feedback and scores two-reply exchanges in separate calls. Scores range from 0 to 2 per dimension and 0 to 6 overall. Gap to AIDA is AIDA\textquoteright{}s mean total minus each baseline\textquoteright{}s.}
\label{tab:depguide-quality}
\centering
\setlength{\tabcolsep}{0pt}
\small
\renewcommand{\arraystretch}{0.96}
\begin{tabular*}{\linewidth}{@{\extracolsep{\fill}}p{.25\linewidth}>{\centering\arraybackslash}p{.12\linewidth}>{\centering\arraybackslash}p{.19\linewidth}>{\centering\arraybackslash}p{.21\linewidth}>{\centering\arraybackslash}p{.10\linewidth}>{\centering\arraybackslash}p{.13\linewidth}@{}}
\toprule
Method & Goal fit\,\scalebox{0.80}{\normalsize$\uparrow$} & Action feasibility\,\scalebox{0.80}{\normalsize$\uparrow$} & Feedback adaptation\,\scalebox{0.80}{\normalsize$\uparrow$} & Total\,\scalebox{0.80}{\normalsize$\uparrow$} & Gap to AIDA \\
\midrule
CBT-LLM~\cite{na-2024-cbt} & 0.737 & 0.490 & 0.323 & 1.551 & \textcolor[HTML]{00B050}{\textbf{+}}3.724 \\
CAMEL-LLAMA3~\cite{lee-etal-2024-cactus} & 1.080 & 0.920 & 1.025 & 3.025 & \textcolor[HTML]{00B050}{\textbf{+}}2.250 \\
Qwen-Max~\cite{alibabacloudqwenmax} & 1.565 & 1.305 & 1.490 & 4.360 & \textcolor[HTML]{00B050}{\textbf{+}}0.915 \\
Qwen3.5-9B~\cite{qwen2026qwen35} & 1.510 & 1.375 & 1.595 & 4.480 & \textcolor[HTML]{00B050}{\textbf{+}}0.795 \\
Gemini-3.5-Flash~\cite{deepmind2026gemini35flash} & 1.680 & 1.575 & \textbf{1.800} & 5.055 & \textcolor[HTML]{00B050}{\textbf{+}}0.220 \\
GLM-5.3-Flash~\cite{zai2026glm53flash} & 1.730 & 1.585 & 1.740 & 5.055 & \textcolor[HTML]{00B050}{\textbf{+}}0.220 \\
DeepSeek-V4-Flash~\cite{deepseek2026v4} & 1.750 & 1.620 & 1.755 & 5.125 & \textcolor[HTML]{00B050}{\textbf{+}}0.150 \\
\midrule
\rowcolor[gray]{0.93}
AIDA (Ours) & \textbf{1.810} & \textbf{1.680} & 1.785 & \textbf{5.275} & -- \\
\bottomrule
\end{tabular*}
\end{minipage}
\end{table*}

As described in Section~\ref{sec:training}, the 994 training trajectories yield 2,982 planner targets and 1,988 reply targets.
The resulting training instances retain their source identifiers and split assignments, and each plan remains linked to the reply it guides.
For auxiliary supervision, we reuse 1,250 training records from CACTUS and CPsDD with their original inputs and targets.
These comprise 375 CACTUS examples for plan generation, 375 CPsDD examples for dialogue strategy selection, and 500 reply generation examples from both corpora.
The source groups in these auxiliary records are disjoint from those in the DepGuide development and test splits.

For initial planning and generation of the first reply, the dialogue history in a DepGuide training instance ends with the user\textquoteright{}s opening message.
For plan revision, it includes the opening message, the first reply, and the user\textquoteright{}s feedback, in that order.
A separate field holds the initial plan and the selected technique.
The planner can therefore compare the intended step with the proposal the user actually received, including any options offered in the first reply.
Each feedback message stays paired with the reply it responds to.

In 139 of the 200 test references, the revised plan names the same CBT technique as the initial plan.
The other 61 specify a conversational action.
Of these, 32 call for offering an optional step, 28 for pausing to listen, and one for clarifying the goal.
When a user declines an exercise, asking permission to continue can be a complete next action.
The model can express such actions in its own words during interactive evaluation.

\subsection{Paired Evaluation Tasks}
\label{sec:paired-tasks}

\emph{Assessment Availability.}
We test whether access to a PHQ-8 total changes the initial plan for the same presenting concern.
For each of the 59 development scenarios with a synthetic total, we run the same planner once with the total and once without it.
The background, opening message, and decoding settings are identical across runs.
We compare the selected CBT techniques and the initial plans, both produced before the user responds to a proposal.
The plans can differ even within the same technique, for example if one proposes a less demanding first step toward the same intervention goal.

\emph{Plan Revision After Feedback.}
For each of the 200 test scenarios, we retain the original plan, the model\textquoteright{}s first reply, and the feedback that reply elicits from the simulated user.
The same dialogue model generates two candidate next replies with the dialogue history, CBT technique, and decoding settings held fixed.
One reply follows the original plan, and the other follows the plan revised in light of the feedback.
This comparison isolates the effect of plan revision on the next action when the dialogue model already has the feedback.

\emph{Evaluation Protocol.}
The test split stores separate records for the evaluated system, the simulated user, and the evaluator.
The system receives the scenario background and opening message.
The simulated user receives a feedback intent and expresses it in response to the system\textquoteright{}s first reply.
Each system thus receives feedback on its own proposal, even when the proposed step differs from the one in the reference trajectory.
Within each pair for the plan revision task, both runs use exactly the same first reply and feedback message.

Each test scenario also carries an evaluation record that specifies what the first action should accomplish, what the feedback requires of the next action, and which assumptions about the user lack support.
The feedback intent given to the simulated user leaves room for several appropriate next actions.
When the user declines an exercise, for example, the model may acknowledge the decision, pause, or offer a different manageable step, depending on the exchange.
Paired scoring uses a common rubric that follows the same principle.
The evaluator uses the shared dialogue to identify which part of the proposal the user accepted, questioned, or declined, so a reply can receive credit for addressing the user\textquoteright{}s reaction even when its wording or proposed step differs from the reference.

For paired scoring, the automated evaluator receives only the shared dialogue, the two candidate replies, and a common rubric.
We withhold both plans and the condition labels.
Each reply is scored from 0 to 2 on each of two dimensions.
Feedback fit measures how well a reply addresses the user\textquoteright{}s stated reaction.
Action feasibility measures whether the proposed step is clear and manageable in that situation.
A focused clarification or an appropriate pause can satisfy both criteria.
We present each pair in both orders.
For each reply, we average the two ratings on each dimension and sum the two averages to obtain the combined score.
Within each scenario, we subtract the score of the reply that follows the original plan from the score of the reply that follows the revised plan.

\setcounter{topnumber}{1}
\setcounter{bottomnumber}{1}
\setcounter{totalnumber}{2}
\setcounter{dbltopnumber}{1}
\renewcommand{\topfraction}{0.72}
\renewcommand{\bottomfraction}{0.42}
\renewcommand{\textfraction}{0.28}
\renewcommand{\dbltopfraction}{0.65}
\clubpenalty=10000
\widowpenalty=10000

\setlength{\textfloatsep}{8pt plus 2pt minus 2pt}
\setlength{\dbltextfloatsep}{8pt plus 2pt minus 2pt}
\setlength{\floatsep}{8pt plus 2pt minus 1pt}
\setlength{\intextsep}{9pt plus 2pt minus 1pt}
\section{Experiments}
\label{sec:experiments}
\begin{figure*}[!t]
\centering
\includegraphics[width=0.97\textwidth]{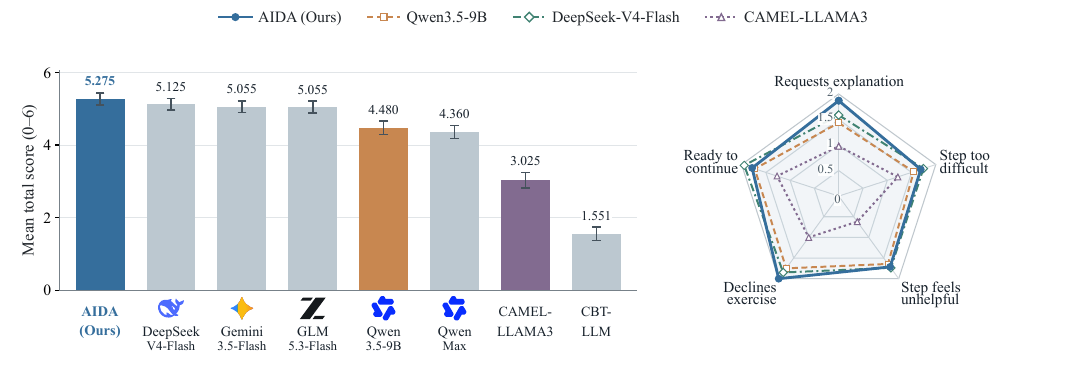}
\caption{Intervention quality on 200 DepGuide test scenarios, scored by GPT-6 Luna. Left, mean totals out of 6 combine goal fit, action feasibility, and feedback adaptation, each out of 2. Right, mean feedback adaptation out of 2 across five prespecified feedback intents for AIDA, Qwen3.5-9B, DeepSeek-V4-Flash, and CAMEL-LLAMA3. Higher scores indicate better performance.}
\label{fig:depguide-intervention-profile}
\end{figure*}

\subsection{Experimental Setup}

Section~\ref{sec:severity-results} evaluates how accurately AIDA estimates PHQ-8 totals from DAIC-WOZ interviews, and Section~\ref{sec:intervention-quality} evaluates how well it proposes and adapts intervention steps on DepGuide.
In Section~\ref{sec:paired-decisions}, we isolate the effect of plan revision on the next reply by holding the dialogue model and user feedback fixed.
Section~\ref{sec:planning-execution} then measures the gain from adding the planner to the backbone and the additional gain from using the trained dialogue model to generate replies.
Section~\ref{sec:source-sensitivity} shows that AIDA\textquoteright{}s gain over its backbone and the gain from plan revision both hold when the source groups associated with each family are excluded in turn.

\emph{Datasets and Metrics.}
On DAIC-WOZ~\cite{ringeval2017avec}, we predict one PHQ-8 total per participant interview.
We use the official training split of 107 participants and select checkpoints by mean absolute error (MAE) on the 34 development interviews for which we have transcripts.
We compute MAE and root mean squared error (RMSE) across all 47 interviews in the official test split using continuous, unclipped predictions on the PHQ-8 scale.
We evaluate all 200 DepGuide test scenarios, each consisting of a brief dialogue about one presenting concern.
The evaluator scores the two system replies together on goal fit, action feasibility, and feedback adaptation.
Each dimension is scored from 0 to 2, for a total of 0 to 6.

\emph{Baselines.}
For Symptom Prediction and MeBERT+ALL, we use the test MAEs reported by Milintsevich et al.~\cite{milintsevich2023symptom,milintsevich2024lexicon}, each averaged over five runs.
We take the test scores for the dual encoder with warm start and the random forest (RF) baseline of Sun et al.~\cite{sun2017rf} from Table~4 of Lau et al.~\cite{lau2023dual}.
Table~\ref{tab:daic-severity} also includes the support vector machine (SVM) baseline of Dai et al.~\cite{dai2021context}.
On DepGuide, we compare AIDA with direct generation by its Qwen3.5-9B backbone, general-purpose language models, and counseling models.

\emph{Evaluation Protocol.}
\begin{table}[!b]
\caption{Mean ratings from one blinded expert on the first 60 pairs in randomized DepGuide test order, comparing AIDA with direct Qwen3.5-9B generation. Complete two-reply exchanges are scored from 0 to 2 per dimension and 0 to 6 overall.}
\label{tab:expert-dialogue}
\centering
\footnotesize
\setlength{\tabcolsep}{0pt}
\renewcommand{\arraystretch}{1.08}
\begin{tabular*}{\columnwidth}{@{}p{.30\columnwidth}>{\centering\arraybackslash}p{.14\columnwidth}>{\centering\arraybackslash}p{.20\columnwidth}>{\centering\arraybackslash}p{.23\columnwidth}>{\centering\arraybackslash}p{.13\columnwidth}@{}}
\toprule
Method & \shortstack{Goal\\fit\,$\uparrow$} & \shortstack{Action\\feasibility\,$\uparrow$} & \shortstack{Feedback\\adaptation\,$\uparrow$} & Total\,$\uparrow$ \\
\midrule
Qwen3.5-9B~\cite{qwen2026qwen35} & 1.350 & 1.350 & 1.067 & 3.767 \\
\midrule
\rowcolor[gray]{0.93}
AIDA (Ours) & \textbf{1.900} & \textbf{1.900} & \textbf{1.800} & \textbf{5.600} \\
\bottomrule
\end{tabular*}
\end{table}
For each DepGuide test scenario, all systems receive the same opening message and, when available, the same synthetic PHQ-8 total.
We use separate calls to GPT-6 Luna to simulate user feedback and to score complete exchanges.
The simulator receives the same feedback intent across systems and expresses it in response to each system\textquoteright{}s own first reply.
The evaluator receives the scenario context, the available assessment, and the complete exchange.
We withhold model identities, internal plans, and reference replies.
For the plan revision comparison, both conditions use the same first reply and feedback, as described in Section~\ref{sec:paired-tasks}.
For paired comparisons, we estimate 95\% confidence intervals (CIs) from 2,000 bootstrap samples drawn over source groups, keeping scenarios of shared origin together.

\begin{figure*}[!t]
\centering
\includegraphics[pagebox=cropbox,width=0.99\textwidth]{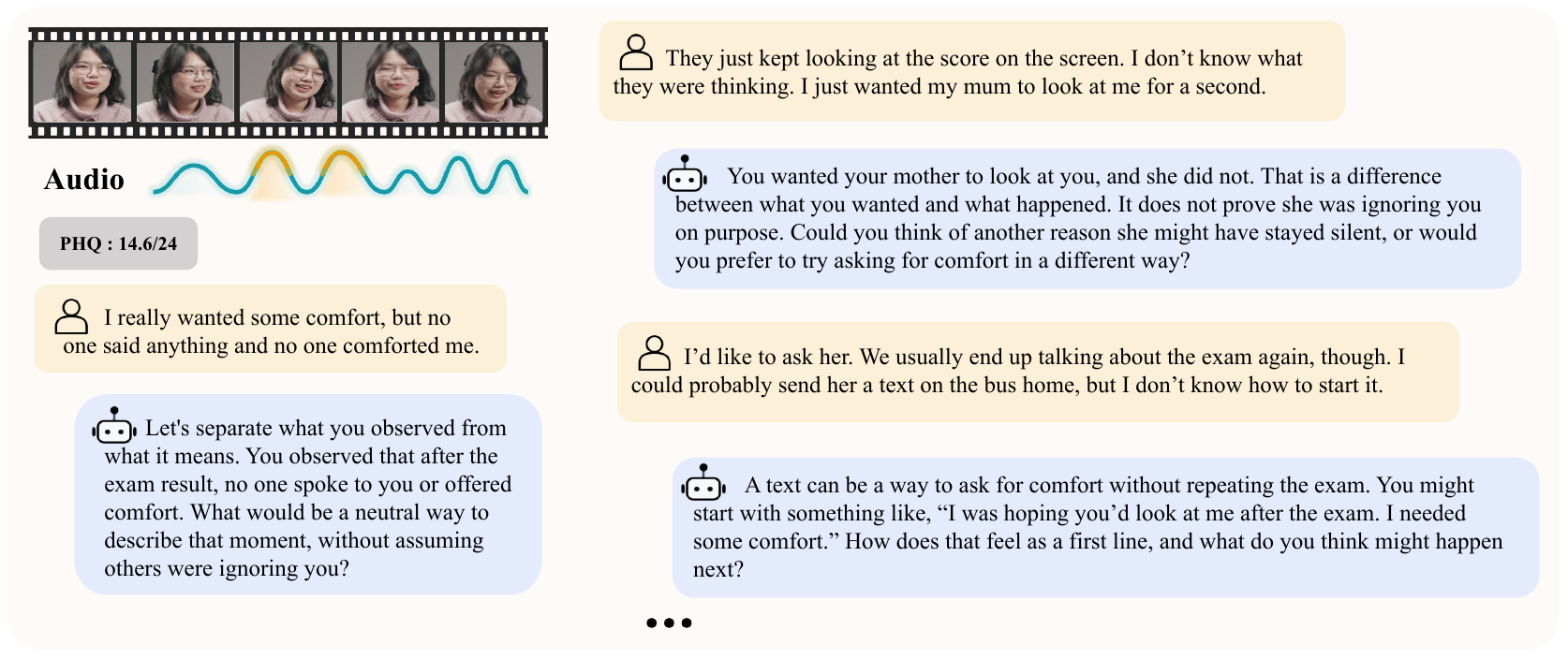}
\caption{An AIDA dialogue about seeking comfort after an exam. Video, audio, and the opening concern are shown with a PHQ-8 estimate of 14.6 out of 24. Across two feedback turns, AIDA helps the user distinguish observations from interpretations and identify a concrete way to ask her mother for comfort.}
\label{fig:model-outputs}
\end{figure*}

\emph{Implementation Details.}
We initialize the text branch of the multimodal severity estimator with the weights of the trained text regressor.
For the first five epochs, we freeze these weights and train the acoustic and visual projections and gates.
We then train both parameter groups jointly with AdamW, using a learning rate of $3\times10^{-4}$ for the projections and gates and $3\times10^{-5}$ for the text branch.
Minibatches contain up to 16 interviews.
During training, we independently drop each nontext modality for an entire interview with probability 0.1.
Training runs for at most 100 epochs and stops early if development MAE does not improve for 20 epochs.

For each participant turn, we pool frames over the union of its speech intervals, counting frames in overlapping intervals once and excluding those in the gaps between transcript rows.
We select acoustic frames by time index and facial frames by recorded timestamp, retaining successfully tracked facial frames with a confidence of at least 0.8.
For each of the 74 COVAREP descriptors and five formant features, we compute the mean and standard deviation from valid observations within the turn, yielding 158 acoustic features.
The same statistics for 20 facial action unit measurements, 12 gaze coordinates, and six head pose coordinates yield 76 visual features.
The sentence encoder produces a 768-dimensional text embedding for each turn.
If neither nontext modality provides a valid measurement anywhere in an interview, we use the separately trained text regressor.
All 47 test interviews contain valid acoustic and visual measurements.

The planner and dialogue model use separate LoRA adapters on the attention, sequence mixing, and feedforward projections of the shared backbone.
For both adapters, we set the rank to 16, the scaling parameter $\alpha$ to 32, and the dropout to 0.05.
We store backbone weights in bfloat16 and adapter weights in float32.
We use a context limit of 8,192 tokens and accumulate gradients over 16 single-example microbatches.
Learning rates are $5\times10^{-6}$ for the planner and $10^{-5}$ for the dialogue model, with a warmup fraction of 0.05.

\subsection{Depression Severity Estimation}
\label{sec:severity-results}

On the official DAIC-WOZ test set, Table~\ref{tab:daic-severity} shows that AIDA predicts PHQ-8 totals with the lowest reported MAE and RMSE, 3.37 and 4.21, respectively.
LMIQ~\cite{rosenman-etal-2024-llm}, the closest prior method in this comparison, uses questionnaire responses inferred from interview transcripts as features and reports an MAE of 3.46 and an RMSE of 4.30.
The topic modeling based approach of Gong and Poellabauer~\cite{gong2017topic} and the SVM of Dai et al.~\cite{dai2021context} both combine text, audio, and visual cues, with reported MAEs of 3.96 and 3.98, respectively, about 0.6 above that of AIDA.
On the same 47 test interviews, the text-only variant shares the multimodal estimator\textquoteright{}s architecture for aggregating participant turns and achieves an MAE of 3.38 and an RMSE of 4.22.
The turn aggregation architecture therefore accounts for most of AIDA\textquoteright{}s advantage over LMIQ, and adding acoustic and facial cues further reduces both errors.

\begin{table}[!b]
\caption{Effect of plan revision in 200 paired DepGuide scenarios. History, feedback, technique, dialogue model, and decoding are fixed. GPT-6 Luna scores replies 0 to 2 per dimension and 0 to 4 overall. Gains are Revised minus Original, averaged over both orders, with 95\% source-group bootstrap CIs.}
\label{tab:plan-revision}
\centering
\footnotesize
\setlength{\tabcolsep}{0pt}
\begin{tabular*}{\columnwidth}{@{\extracolsep{\fill}}p{.28\columnwidth}*{2}{>{\centering\arraybackslash}p{.15\columnwidth}}>{\centering\arraybackslash}p{.14\columnwidth}>{\centering\arraybackslash}p{.28\columnwidth}@{}}
\toprule
Metric & Original & Revised & Gain & 95\% CI \\
\midrule
Feedback fit\,\scalebox{0.80}{\normalsize$\uparrow$} & 1.5475 & \textbf{1.7300} & +0.1825 & [0.078, 0.287] \\
Action feasibility\,\scalebox{0.80}{\normalsize$\uparrow$} & 1.5550 & \textbf{1.7050} & +0.1500 & [0.059, 0.241] \\
Total\,\scalebox{0.80}{\normalsize$\uparrow$} & 3.1025 & \textbf{3.4350} & +0.3325 & [0.147, 0.522] \\
\bottomrule
\end{tabular*}
\end{table}

\subsection{Intervention Quality on DepGuide}
\label{sec:intervention-quality}

Table~\ref{tab:depguide-quality} shows that AIDA achieves a mean total score of 5.275 across the 200 DepGuide test scenarios, the highest among the eight systems compared.
Direct generation with the same Qwen3.5-9B backbone yields a mean of 4.480, giving AIDA a mean paired gain of 0.795, with a 95\% CI from 0.566 to 1.030.
In each scenario, both systems receive the same opening, and the simulated user expresses the same feedback intent in response to each system\textquoteright{}s own proposal.
The comparison covers both the initial action and its adaptation after feedback.
AIDA scores 0.150 above DeepSeek-V4-Flash and 0.220 above both Gemini-3.5-Flash and GLM-5.3-Flash.
Counseling models CAMEL-LLAMA3 and CBT-LLM trail AIDA by 2.250 and 3.724, respectively.

AIDA scores higher than its backbone on all three dimensions.
Mean goal fit rises from 1.510 to 1.810 and action feasibility from 1.375 to 1.680, giving AIDA the highest scores in Table~\ref{tab:depguide-quality} on these two dimensions.
Mean feedback adaptation rises from 1.595 to 1.785.
As shown in the right panel of Fig.~\ref{fig:depguide-intervention-profile}, this advantage in feedback adaptation holds in all five feedback categories.
The gap is largest when the user requests an explanation.
Across these 46 scenarios, mean feedback adaptation is 1.870 for AIDA and 1.435 for the backbone.
Fig.~\ref{fig:model-outputs} illustrates how AIDA uses feedback in a separate dialogue about seeking comfort after an exam.
When the user says she could text her mother but does not know how to begin, AIDA draws on her earlier words to suggest an opening line that expresses her need for comfort.

In Table~\ref{tab:expert-dialogue}, ratings from one blinded expert on the first 60 pairs of complete dialogues in the randomized DepGuide test order show the same advantage.
Using the same three dimensions as the automated evaluator, the expert gives AIDA a mean total score of 5.600 and Qwen3.5-9B a mean of 3.767.
AIDA receives a higher total in 46 of the 60 pairs.
Goal fit and action feasibility each average 1.900 for AIDA and 1.350 for the backbone.
Feedback adaptation shows the largest gap in the expert ratings, with means of 1.800 for AIDA and 1.067 for the backbone.
This gap is 0.733 on these 60 pairs and 0.190 in the automated evaluation of all 200 scenarios.

\subsection{Paired Analyses of Intervention Decisions}
\label{sec:paired-decisions}

Table~\ref{tab:plan-revision} shows that revising the plan improves the next reply even when the dialogue model already has the user\textquoteright{}s feedback.
In both conditions, the same model receives the opening message, its first reply, and the feedback.
It can therefore address the obstacle even under the original plan.
Across the 200 paired scenarios, the mean combined score for feedback fit and action feasibility rises from 3.103 with the original plan to 3.435 with the revised plan.
The mean paired gain is 0.333, with a 95\% CI from 0.147 to 0.522.
Feedback fit increases by 0.183 and action feasibility by 0.150.

\begin{figure}[!b]
\centering
\includegraphics[width=\columnwidth]{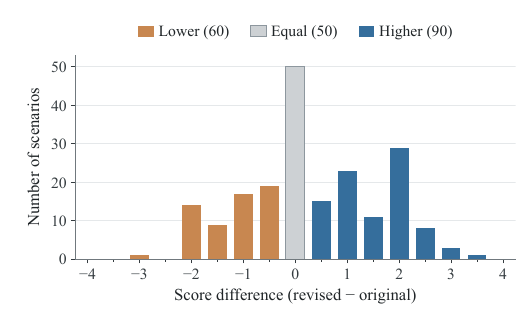}
\caption{Paired effects of plan revision on 200 DepGuide test scenarios. The horizontal axis shows revised-plan minus original-plan reply scores, and the vertical axis counts scenarios. Scores combine feedback fit and action feasibility for a total out of 4 and are averaged over both presentation orders. History, feedback, CBT technique, and dialogue model are held fixed.}
\label{fig:paired-score-distribution}
\end{figure}

In the 140 Chinese scenarios, the mean paired gain is 0.332, with a 95\% CI from 0.104 to 0.557.
In the 60 English scenarios, it is 0.333, with a 95\% CI from 0.042 to 0.643.
Fig.~\ref{fig:paired-score-distribution} shows the distribution of paired differences.
In one case, the user finds a question about facts and inferences unhelpful and asks for a different small step.
With the original plan, the model asks what brought on the user\textquoteright{}s grief that day and what remains uncertain.
With the revised plan, it offers an optional exercise in which the user notices one thing happening now and considers whether it matches how they feel.

\begin{table}[!t]
\caption{Planning and execution contributions on 200 DepGuide scenarios. GPT-6 Luna rates two-reply exchanges on goal fit, action feasibility, and feedback adaptation, each scored from 0 to 2 for a total out of 6. All covers the full set. With and Without denote the 120 scenarios with synthetic PHQ-8 totals and the 80 without. Gains compare adjacent configurations across all scenarios, with 95\% source-group bootstrap CIs.}
\label{tab:planning-execution}
\centering
\footnotesize
\setlength{\tabcolsep}{0pt}
\begin{tabular*}{\columnwidth}{@{\extracolsep{\fill}}p{.31\columnwidth}>{\centering\arraybackslash}p{.11\columnwidth}>{\centering\arraybackslash}p{.105\columnwidth}>{\centering\arraybackslash}p{.145\columnwidth}>{\centering\arraybackslash}p{.125\columnwidth}>{\centering\arraybackslash}p{.205\columnwidth}@{}}
\toprule
 & & \multicolumn{2}{c}{PHQ-8 total} & \multicolumn{2}{c}{Paired gain} \\
\cmidrule(lr){3-4}\cmidrule(l){5-6}
Configuration & All\,\scalebox{0.80}{\normalsize$\uparrow$} & With\,\scalebox{0.80}{\normalsize$\uparrow$} & Without\,\scalebox{0.80}{\normalsize$\uparrow$} & Mean & 95\% CI \\
\midrule
Qwen3.5-9B~\cite{qwen2026qwen35} & 4.480 & 4.308 & 4.738 & \multicolumn{2}{c}{Reference} \\
Planner + backbone & 4.870 & 5.008 & 4.663 & +0.390 & [0.153, 0.597] \\
\midrule
\rowcolor[gray]{0.93}
AIDA (Ours) & \textbf{5.275} & \textbf{5.292} & \textbf{5.250} & +0.405 & [0.193, 0.629] \\
\bottomrule
\end{tabular*}
\end{table}

We next vary the planner\textquoteright{}s access to the latest user feedback.
In each of the 200 test scenarios, the planner revises the same initial plan once with the feedback and once without it.
The dialogue model receives the feedback in both conditions.
In the blinded evaluation of the replies, mean action feasibility is 0.110 higher when the planner received the feedback, with a 95\% CI from 0.013 to 0.205.
The mean gain in the combined score is 0.213, with a 95\% CI from 0.018 to 0.400.
On the development set, providing the PHQ-8 total changes the initial plan in all 59 paired scenarios, and in 58 of them the change stays within the same CBT technique.
We report both comparisons in full in the supplementary material.

\subsection{Contributions of Planning and Execution}
\label{sec:planning-execution}

In Table~\ref{tab:planning-execution}, we compare direct generation by Qwen3.5-9B with two configurations that use the AIDA planner.
All three complete the same 200 test scenarios, and the simulated user responds to each configuration\textquoteright{}s first reply.
When the backbone follows the planner\textquoteright{}s plan, the mean exchange score rises from 4.480 to 4.870, a paired gain of 0.390, with a 95\% CI from 0.153 to 0.597.
Goal fit shows the largest increase, from 1.510 to 1.660.
The mean score rises from 4.308 to 5.008 in the 120 scenarios with a synthetic PHQ-8 total.

With the planner held fixed, replacing the backbone executor with the trained dialogue model raises the mean score from 4.870 to 5.275.
The paired gain is 0.405, with a 95\% CI from 0.193 to 0.629.
Action feasibility shows the largest increase, from 1.485 for the backbone\textquoteright{}s proposals to 1.680 for those of the trained dialogue model.
The mean exchange score rises in both subsets, from 5.008 to 5.292 with a synthetic PHQ-8 total and from 4.663 to 5.250 without one.
AIDA thus ranks first among the three configurations in each subset.
The two gains of 0.390 and 0.405 sum to AIDA\textquoteright{}s advantage of 0.795 over direct generation in Table~\ref{tab:depguide-quality}.

Training also sharpens the action that the planner proposes after feedback.
In a separate test, Qwen3.5-9B and the trained planner each revise the same initial plan once, given the same history and feedback.
The same trained dialogue model generates both replies, with decoding settings and token limits matched at each stage.
Across the 199 scenarios scored in both presentation orders, using the trained planner raises mean action feasibility from 1.568 to 1.681, a paired gain of 0.113, with a 95\% CI from 0.018 to 0.205.
We report all metrics for this comparison in the supplementary material.

Table~\ref{tab:assessment-informed-replies} compares how AIDA and its Qwen3.5-9B backbone respond to feedback in 120 DepGuide scenarios.
AIDA\textquoteright{}s planner and the backbone used for direct generation receive the same synthetic PHQ-8 total and eight item scores.
AIDA uses the assessment and the user\textquoteright{}s concern to plan an initial step, and within each pair, the simulated user responds to each system\textquoteright{}s own proposal with the same feedback intent.
Response focus shows the largest gain, rising by 0.608 from 1.246 to 1.854, and action feasibility rises by 0.271 from 1.475 to 1.746.
Both 95\% CIs lie above zero.
With the planner and dialogue model fixed, adding the eight item scores to the total raises response focus after feedback from 1.692 to 1.821, as detailed in the supplementary material.

\begin{table}[htb]
\centering
\caption{Assessment-informed replies to feedback in 120 paired DepGuide scenarios. Systems receive identical synthetic PHQ-8 totals and item scores, with matched feedback intents. GPT-6 Luna sees all items and scores each metric from 0 to 2. Gains are AIDA minus Qwen3.5-9B, averaged over both orders. Bold gains have 95\% source-group bootstrap CIs above zero.}
\label{tab:assessment-informed-replies}
\footnotesize
\setlength{\tabcolsep}{0pt}
\begin{tabular*}{\columnwidth}{@{\extracolsep{\fill}}lcccc@{}}
\toprule
Metric $\uparrow$ & \shortstack{Qwen3.5-9B\\\cite{qwen2026qwen35}} & \shortstack{AIDA\\(Ours)} & Gain & 95\% CI \\
\midrule
Feedback adaptation & 1.550 & 1.646 & $+0.096$ & $[-0.033,\,0.227]$ \\
Action feasibility & 1.475 & 1.746 & $\mathbf{+0.271}$ & $\mathbf{[0.157,\,0.387]}$ \\
Response focus & 1.246 & 1.854 & $\mathbf{+0.608}$ & $\mathbf{[0.521,\,0.697]}$ \\
\bottomrule
\end{tabular*}
\end{table}

\subsection{Sensitivity to the Composition of DepGuide}
\label{sec:source-sensitivity}

Both of AIDA\textquoteright{}s main gains hold across the composition of DepGuide.
Its five source families contribute different kinds of intervention decisions, from choosing an initial action to adapting a CBT exercise that a user finds difficult, and they supply between 10 and 70 of the 200 test scenarios.
For each family in turn, we exclude every test scenario from a source group represented in that family and recompute two paired gains from the original scores on the retained scenarios.
The first is AIDA\textquoteright{}s gain over direct generation by its backbone on complete exchanges.
The second is the gain from following the revised plan when the dialogue model already has the user\textquoteright{}s feedback.
Table~\ref{tab:source-exclusion} reports both gains for each exclusion.

\begin{table}[htb]
\centering
\caption{Source sensitivity of paired gains on DepGuide. Rows exclude all source groups linked to each named family. Retained reports remaining cases and groups. Using GPT-6 Luna ratings, Exchange is AIDA minus direct Qwen3.5-9B generation out of 6. Revision measures reply gains from revised over original plans in feedback fit and action feasibility out of 4 under fixed feedback. MIRROR/ESConv includes FailedESConv.}
\label{tab:source-exclusion}
\footnotesize
\begin{tabular*}{\columnwidth}{@{\extracolsep{\fill}}lcccc@{}}
\toprule
 & \multicolumn{2}{c}{Retained} & \multicolumn{2}{c}{Paired gain} \\
\cmidrule(lr){2-3}\cmidrule(l){4-5}
Excluded family & Cases & Groups & Exchange & Revision \\
\midrule
CPsDD & 130 & 114 & +0.708 & +0.335 \\
CACTUS & 150 & 134 & +0.827 & +0.380 \\
DESC & 150 & 141 & +0.760 & +0.263 \\
MIRROR/ESConv & 160 & 150 & +0.856 & +0.316 \\
Psy-Insight/PsyDTCorpus & 190 & 171 & +0.811 & +0.342 \\
\bottomrule
\end{tabular*}
\end{table}

Table~\ref{tab:source-exclusion} shows that AIDA retains its advantage on complete exchanges under every exclusion, with gains from 0.708 to 0.856, compared with 0.795 on the full test set.
Following the revised plan also yields a higher mean in all five retained subsets, with gains from 0.263 to 0.380, compared with 0.333 on the full set.
Both gains therefore remain positive whichever family is excluded, so neither result depends on any single family.
We exclude whole source groups because ten test groups contribute to both DESC and the MIRROR and ESConv family, and omitting only the scenarios labeled DESC would keep one related scenario for each of them.
The exclusions retain between 130 and 190 scenarios.


\section{Conclusion}
\label{sec:conclusion}

AIDA links multimodal depression assessment to CBT-based intervention through an explicit, revisable plan for the next action.
Its multimodal estimator predicts a PHQ-8 total from facial, acoustic, and linguistic cues.
The planner chooses a first step from the user\textquoteright{}s goal and readiness to act, drawing on the severity estimate when available, and revises the plan in response to the user\textquoteright{}s feedback on that step.
DepGuide, our bilingual benchmark, contains 1,292 decision trajectories that link initial and revised plans to the actions proposed by the dialogue model.
On the official DAIC-WOZ test set, AIDA achieves an MAE of 3.37, the lowest among the methods compared.
On DepGuide, AIDA outscores direct generation with its Qwen3.5-9B backbone by 0.795 on two-reply exchanges.
With dialogue history and user feedback held fixed, switching from the original to the revised plan raises the next reply\textquoteright{}s combined score for feedback fit and action feasibility by 0.333.
These findings support evaluating adaptation by asking whether the next proposed step addresses the difficulty the user reports while still serving their goal.

\section*{Acknowledgments}
This work was supported in part by the National Natural Science Foundation of China under Grants 62606208, 62606209, 62227807, and U24B20186, by the National Science and Technology Major Project on Brain Science and Brain-like Intelligence Technology under Grants 2021ZD0200600 and 2021ZD0200408, and by the Talent Scientific Fund of Lanzhou University.
We thank the WQ \& UCAS Research Academy Intelligent Computing Center and the Supercomputing Center of Lanzhou University for support.

\flushbottom
\bibliographystyle{IEEEtran}
\bibliography{references}

@article{shen2026emosavior,
  author = {Jian Shen and Kexin Zhu and Ruirui Ma and Wenbo Hu and Xiaolin Tan and Nanxi Deng and Xinnan Zhou and Qiyu Liu and Changlong Li and Wentian Xu and Chen Xu and Yanan Zhang and Bin Hu},
  title = {{EmoSavior}: Depression recognition and intervention via multimodal physiological signals and large language models},
  journal = {Information Fusion},
  volume = {127},
  pages = {103772},
  year = {2026},
  doi = {10.1016/j.inffus.2025.103772}
}

@inproceedings{gong2017topic,
  author = {Yuan Gong and Christian Poellabauer},
  title = {Topic Modeling Based Multi-modal Depression Detection},
  booktitle = {Proceedings of the 7th Annual Workshop on Audio/Visual Emotion Challenge},
  pages = {69--76},
  year = {2017},
  doi = {10.1145/3133944.3133945}
}

@techreport{nice2022depression,
  author = {{National Institute for Health and Care Excellence}},
  title = {Depression in adults: treatment and management},
  institution = {National Institute for Health and Care Excellence},
  type = {{NICE} guideline},
  number = {NG222},
  year = {2022},
  url = {https://www.nice.org.uk/guidance/ng222/chapter/recommendations}
}

@article{richards2017cobra,
  author = {David A. Richards and others},
  title = {Cost and Outcome of {BehaviouRal Activation} ({COBRA}): a randomised controlled trial of behavioural activation versus cognitive--behavioural therapy for depression},
  journal = {Health Technology Assessment},
  volume = {21},
  number = {46},
  pages = {1--366},
  year = {2017},
  doi = {10.3310/hta21460},
  note = {See Appendix 8, {COBRA Trial CBT Protocol: Clinical Practice Manual}},
  url = {https://www.ncbi.nlm.nih.gov/books/NBK448289/bin/10-50-14-app8.pdf}
}

@inproceedings{lee-etal-2024-cactus,
  author = {Lee, Suyeon and Kim, Sunghwan and Kim, Minju and Kang, Dongjin and Yang, Dongil and Kim, Harim and Kang, Minseok and Jung, Dayi and Kim, Min Hee and Lee, Seungbeen and Chung, Kyong-Mee and Yu, Youngjae and Lee, Dongha and Yeo, Jinyoung},
  title = {{Cactus}: Towards Psychological Counseling Conversations using Cognitive Behavioral Theory},
  booktitle = {Findings of the Association for Computational Linguistics: {EMNLP} 2024},
  pages = {14245--14274},
  year = {2024},
  publisher = {Association for Computational Linguistics},
  doi = {10.18653/v1/2024.findings-emnlp.832},
  url = {https://aclanthology.org/2024.findings-emnlp.832/}
}

@inproceedings{seo-lee-2024-diagesc,
  author = {Seo, Seungyeon and Lee, Gary Geunbae},
  title = {{DiagESC}: Dialogue Synthesis for Integrating Depression Diagnosis into Emotional Support Conversation},
  booktitle = {Proceedings of the 25th Annual Meeting of the Special Interest Group on Discourse and Dialogue},
  pages = {686--698},
  year = {2024},
  publisher = {Association for Computational Linguistics},
  doi = {10.18653/v1/2024.sigdial-1.59},
  url = {https://aclanthology.org/2024.sigdial-1.59/}
}

@inproceedings{zhao-etal-2026-hears,
  title = {It Hears, It Sees too: Multi-Modal {LLM} for Depression Detection By Integrating Visual Understanding into Audio Language Models},
  author = {Zhao, Xiangyu and Shen, Yaling and Jiang, Yiwen and Wang, Zimu and Liu, Jiahe and Cheng, Maxmartwell H and Oliveira, Guilherme C and Desimone, Robert and Dwyer, Dominic and Ge, Zongyuan},
  booktitle = {Findings of the {A}ssociation for {C}omputational {L}inguistics: {IJCNLP}-{AACL} 2026},
  year = {2026},
  pages = {4185--4196},
  url = {https://aclanthology.org/2026.findings-aacl.211/}
}

@inproceedings{rosenman-etal-2024-llm,
  title = {{LLM} Questionnaire Completion for Automatic Psychiatric Assessment},
  author = {Rosenman, Gony and Hendler, Talma and Wolf, Lior},
  booktitle = {Findings of the {A}ssociation for {C}omputational {L}inguistics: {EMNLP} 2024},
  year = {2024},
  pages = {403--415},
  doi = {10.18653/v1/2024.findings-emnlp.23}
}

@inproceedings{liu-etal-2021-towards,
  title = {Towards Emotional Support Dialog Systems},
  author = {Liu, Siyang and Zheng, Chujie and Demasi, Orianna and Sabour, Sahand and Li, Yu and Yu, Zhou and Jiang, Yong and Huang, Minlie},
  booktitle = {Proceedings of the 59th Annual Meeting of the {A}ssociation for {C}omputational {L}inguistics and the 11th International Joint Conference on Natural Language Processing (Volume 1: Long Papers)},
  year = {2021},
  pages = {3469--3483},
  doi = {10.18653/v1/2021.acl-long.269}
}

@inproceedings{cheng-etal-2022-improving,
  title = {Improving Multi-turn Emotional Support Dialogue Generation with Lookahead Strategy Planning},
  author = {Cheng, Yi and Liu, Wenge and Li, Wenjie and Wang, Jiashuo and Zhao, Ruihui and Liu, Bang and Liang, Xiaodan and Zheng, Yefeng},
  booktitle = {Proceedings of the 2022 Conference on Empirical Methods in Natural Language Processing},
  year = {2022},
  pages = {3014--3026},
  doi = {10.18653/v1/2022.emnlp-main.195}
}

@inproceedings{lee-etal-2026-psy,
  title = {{PSY}-{STEP}: From Surface Problems to Underlying Beliefs through Structured Therapeutic Targets and Action Sequences},
  author = {Lee, Jihyun and Min, Yejin and Jeon, Yejin and Yang, Sungjun and Kim, Hyounghun and Lee, Gary},
  booktitle = {Findings of the {A}ssociation for {C}omputational {L}inguistics: {EMNLP} 2026},
  year = {2026},
  pages = {1637--1675},
  doi = {10.18653/2026.findings-emnlp.81}
}

@inproceedings{kim-etal-2025-mirror,
  title = {{MIRROR}: Multimodal Cognitive Reframing Therapy for Rolling with Resistance},
  author = {Kim, Subin and Kim, Hoonrae and Lee, Jihyun and Jeon, Yejin and Lee, Gary},
  booktitle = {Proceedings of the 2025 Conference on Empirical Methods in Natural Language Processing},
  year = {2025},
  pages = {14840--14869},
  doi = {10.18653/v1/2025.emnlp-main.751}
}

@inproceedings{wang-etal-2026-steering,
  title = {Steering the Compass: Aligning Dynamic Psychological Counseling Conversations with Cognitive Behavioral Therapy Strategies},
  author = {Wang, Zimu and Jiang, Yiwen and Zhao, Xiangyu and Shen, Yaling and Liu, Jiahe and Fong, Stephanie and Cheng, Maxmartwell H and Oliveira, Guilherme C and Nguyen, Anh and Desimone, Robert and Nelson, Barnaby and Dwyer, Dominic and Ge, Zongyuan},
  booktitle = {Proceedings of the 2026 Conference on Empirical Methods in Natural Language Processing},
  year = {2026},
  pages = {51994--52014},
  doi = {10.18653/2026.emnlp-main.2285}
}

@inproceedings{zhang-etal-2025-cbt,
  title = {{CBT}-Bench: Evaluating Large Language Models on Assisting Cognitive Behavior Therapy},
  author = {Zhang, Mian and Yang, Xianjun and Zhang, Xinlu and Labrum, Travis and Chiu, Jamie C. and Eack, Shaun M. and Fang, Fei and Wang, William Yang and Chen, Zhiyu},
  booktitle = {Proceedings of the 2025 Conference of the Nations of the {A}mericas Chapter of the {A}ssociation for {C}omputational {L}inguistics: Human Language Technologies (Volume 1: Long Papers)},
  year = {2025},
  pages = {3864--3900},
  doi = {10.18653/v1/2025.naacl-long.196}
}

@inproceedings{pan-etal-2026-psycheval,
  title = {{P}sych{E}val: A Multi-Session and Multi-Therapy Benchmark for High-Realism {AI} Psychological Counselor},
  author = {Pan, Qianjun and Wang, Junyi and Zhou, Jie and Yang, Yutao and Li, Junsong and Xu, Kaiyin and Zhou, Yougen and Li, Yihan and Zhao, JingYuan and Chen, Qin and Zhou, Ningning and Chen, Kai and He, Liang},
  booktitle = {Findings of the {A}ssociation for {C}omputational {L}inguistics: {ACL} 2026},
  year = {2026},
  pages = {22192--22212},
  doi = {10.18653/v1/2026.findings-acl.1115}
}

@inproceedings{ringeval2017avec,
  author = {Fabien Ringeval and Bj{\"o}rn Schuller and Michel Valstar and Jonathan Gratch and Roddy Cowie and Stefan Scherer and Sharon Mozgai and Nicholas Cummins and Maximilian Schmitt and Maja Pantic},
  title = {{AVEC} 2017: Real-life Depression, and Affect Recognition Workshop and Challenge},
  booktitle = {Proceedings of the 7th Annual Workshop on Audio/Visual Emotion Challenge},
  year = {2017},
  pages = {3--9},
  doi = {10.1145/3133944.3133953}
}

@article{tang2026counselor,
  author = {Yuanrong Tang and Yu Kang and Yifan Wang and Tianhong Wang and Chen Zhong and Jiangtao Gong},
  title = {A counselor-inspired agent framework for {AI} counselors to enhance client engagement},
  journal = {Technology in Society},
  year = {2026},
  volume = {84},
  pages = {103045},
  doi = {10.1016/j.techsoc.2025.103045}
}

@article{shen2026mmllm,
  author = {Jian Shen and Yu Ma and Haoran Gao and Chenyang Lu and Ruirui Ma and Xinnan Zhou and Wentian Xu and Jiayue Wang and Changlong Li and Yiwen Ding and Ran Wang and Cuixia An and Yanan Zhang and Chen Xu and Bin Hu},
  title = {{MM-LLM} for Depression: Towards an Augmented Intelligent Diagnosis and Intervention by Fusing Multimodal Data and Large Language Models},
  journal = {IEEE Transactions on Affective Computing},
  year = {2026},
  doi = {10.1109/TAFFC.2026.3708457}
}

@article{perdep,
  title = {{PerDepNet}: Personality-Guided Cross-Domain Multitask Learning Network for Automated Video Depression Detection},
  author = {Fang, Zhewei and Lian, Kaiyin and Zhang, Shiqing and Yu, Zhou and Yu, Jun and Ma, Siwei and Tian, Qi},
  journal = {IEEE Transactions on Pattern Analysis and Machine Intelligence},
  year = {2026},
  note = {Early Access},
  doi = {10.1109/TPAMI.2026.3729616}
}

@article{zengaffect,
  title = {A Survey of Affect Recognition Methods: Audio, Visual, and Spontaneous Expressions},
  author = {Zeng, Zhihong and Pantic, Maja and Roisman, Glenn I. and Huang, Thomas S.},
  journal = {IEEE Transactions on Pattern Analysis and Machine Intelligence},
  year = {2009},
  volume = {31},
  number = {1},
  pages = {39--58},
  doi = {10.1109/TPAMI.2008.52}
}

@article{emotic,
  title = {Context Based Emotion Recognition using {EMOTIC} Dataset},
  author = {Kosti, Ronak and Alvarez, Jose M. and Recasens, Adria and Lapedriza, Agata},
  journal = {IEEE Transactions on Pattern Analysis and Machine Intelligence},
  year = {2020},
  volume = {42},
  number = {11},
  pages = {2755--2766},
  doi = {10.1109/TPAMI.2019.2916866}
}

@article{coldfusion,
  title = {{COLD} Fusion: Calibrated and Ordinal Latent Distribution Fusion for Uncertainty-Aware Multimodal Emotion Recognition},
  author = {Tellamekala, Mani Kumar and Amiriparian, Shahin and Schuller, Bj{\"o}rn W. and Andr{\'e}, Elisabeth and Giesbrecht, Timo and Valstar, Michel},
  journal = {IEEE Transactions on Pattern Analysis and Machine Intelligence},
  year = {2024},
  volume = {46},
  number = {2},
  pages = {805--822},
  doi = {10.1109/TPAMI.2023.3325770}
}

@article{sewadb,
  title = {{SEWA DB}: A Rich Database for Audio-Visual Emotion and Sentiment Research in the Wild},
  author = {Kossaifi, Jean and Walecki, Robert and Panagakis, Yannis and Shen, Jie and Schmitt, Maximilian and Ringeval, Fabien and Han, Jing and Pandit, Vedhas and Toisoul, Antoine and Schuller, Bjorn and Star, Kam and Hajiyev, Elnar and Pantic, Maja},
  journal = {IEEE Transactions on Pattern Analysis and Machine Intelligence},
  year = {2021},
  volume = {43},
  number = {3},
  pages = {1022--1040},
  doi = {10.1109/TPAMI.2019.2944808}
}

@article{gcnet,
  title = {{GCNet}: Graph Completion Network for Incomplete Multimodal Learning in Conversation},
  author = {Lian, Zheng and Chen, Lan and Sun, Licai and Liu, Bin and Tao, Jianhua},
  journal = {IEEE Transactions on Pattern Analysis and Machine Intelligence},
  year = {2023},
  volume = {45},
  number = {7},
  pages = {8419--8432},
  doi = {10.1109/TPAMI.2023.3234553}
}

@article{graphsmile,
  title = {Tracing Intricate Cues in Dialogue: Joint Graph Structure and Sentiment Dynamics for Multimodal Emotion Recognition},
  author = {Li, Jiang and Wang, Xiaoping and Zeng, Zhigang},
  journal = {IEEE Transactions on Pattern Analysis and Machine Intelligence},
  year = {2025},
  volume = {47},
  number = {10},
  pages = {8786--8803},
  doi = {10.1109/TPAMI.2025.3581236}
}

@article{darer,
  title = {Relational Temporal Graph Reasoning for Dual-task Dialogue Language Understanding},
  author = {Xing, Bowen and Tsang, Ivor W.},
  journal = {IEEE Transactions on Pattern Analysis and Machine Intelligence},
  year = {2023},
  volume = {45},
  number = {11},
  pages = {13170--13184},
  doi = {10.1109/TPAMI.2023.3289509}
}

@article{merbench,
  title = {{MERBench}: A Unified Evaluation Benchmark for Multimodal Emotion Recognition},
  author = {Lian, Zheng and Sun, Licai and Ren, Yong and Gu, Hao and Sun, Haiyang and Chen, Lan and Liu, Bin and Tao, Jianhua},
  journal = {IEEE Transactions on Pattern Analysis and Machine Intelligence},
  year = {2026},
  volume = {48},
  number = {5},
  pages = {5793--5810},
  doi = {10.1109/TPAMI.2026.3653457}
}

@article{hoeybehavior,
  title = {Value-Directed Human Behavior Analysis from Video Using Partially Observable Markov Decision Processes},
  author = {Hoey, Jesse and Little, James J.},
  journal = {IEEE Transactions on Pattern Analysis and Machine Intelligence},
  year = {2007},
  volume = {29},
  number = {7},
  pages = {1118--1132},
  doi = {10.1109/TPAMI.2007.1145}
}

@article{desatokens,
  title = {Decoupled Seg Tokens Make Stronger Reasoning Video Segmenter and Grounder},
  author = {Dang, Jisheng and Wu, Xudong and Yan, Haowen and Zheng, Huicheng and Zheng, Wei-Shi and Lai, Jianhuang and Hu, Bin and Chua, Tat-Seng},
  journal = {IEEE Transactions on Pattern Analysis and Machine Intelligence},
  year = {2026},
  volume = {48},
  number = {10},
  pages = {11822--11837},
  doi = {10.1109/TPAMI.2026.3696843}
}

@article{fasttrack,
  title = {Fast Track Anything With Sparse Spatio-Temporal Propagation for Unified Video Segmentation},
  author = {Dang, Jisheng and Zheng, Huicheng and Chen, Zhixuan and Li, Zhang and Guo, Yulan and Chua, Tat-Seng},
  journal = {IEEE Transactions on Image Processing},
  year = {2026},
  volume = {35},
  pages = {955--969},
  doi = {10.1109/TIP.2025.3649365}
}

@article{videodecoupling,
  title = {Video Decoupling Networks for Accurate, Efficient, Generalizable, and Robust Video Object Segmentation},
  author = {Dang, Jisheng and Zheng, Huicheng and Guo, Yulan and Lai, Jianhuang and Hu, Bin and Chua, Tat-Seng},
  journal = {IEEE Transactions on Image Processing},
  year = {2026},
  volume = {35},
  pages = {1218--1230},
  doi = {10.1109/TIP.2025.3649360}
}

@article{beyondappearance,
  title = {Beyond Appearance: Multi-Frame Spatio-Temporal Context Memory Networks for Efficient and Robust Video Object Segmentation},
  author = {Dang, Jisheng and Zheng, Huicheng and Xu, Xiaohao and Wang, Longguang and Guo, Yulan},
  journal = {IEEE Transactions on Image Processing},
  year = {2024},
  volume = {33},
  pages = {4853--4866},
  doi = {10.1109/TIP.2024.3423390}
}

@article{isogenous,
  title = {Efficient and Robust Video Object Segmentation Through Isogenous Memory Sampling and Frame Relation Mining},
  author = {Dang, Jisheng and Zheng, Huicheng and Lai, Jinming and Yan, Xu and Guo, Yulan},
  journal = {IEEE Transactions on Image Processing},
  year = {2023},
  volume = {32},
  pages = {3924--3938},
  doi = {10.1109/TIP.2023.3280389}
}

@article{adaptivesparse,
  title = {Adaptive Sparse Memory Networks for Efficient and Robust Video Object Segmentation},
  author = {Dang, Jisheng and Zheng, Huicheng and Xu, Xiaohao and Wang, Longguang and Hu, Qingyong and Guo, Yulan},
  journal = {IEEE Transactions on Neural Networks and Learning Systems},
  year = {2025},
  volume = {36},
  number = {2},
  pages = {3820--3833},
  doi = {10.1109/TNNLS.2024.3357118}
}

@article{synpo,
  title = {{SynPO}: Synergizing Descriptiveness and Preference Optimization for Video Detailed Captioning},
  author = {Dang, Jisheng and Zhang, Yizhou and Ye, Hao and Wang, Teng and Guo, Yulan and Hu, Bin},
  journal = {IEEE Transactions on Image Processing},
  year = {2026},
  volume = {35},
  pages = {3780--3792},
  doi = {10.1109/TIP.2026.3680029}
}

@article{temporospatial,
  title = {Temporo-Spatial Parallel Sparse Memory Networks for Efficient Video Object Segmentation},
  author = {Dang, Jisheng and Zheng, Huicheng and Wang, Bimei and Wang, Longguang and Guo, Yulan},
  journal = {IEEE Transactions on Intelligent Transportation Systems},
  year = {2024},
  volume = {25},
  number = {11},
  pages = {17291--17304},
  doi = {10.1109/TITS.2024.3421623}
}

@article{readsteer,
  title = {Read-Best Is Not Steer-Best: A Probing--Steering Layer Dissociation in Omni-Modal Large Language Models},
  author = {Wang, Yibo and Dang, Jisheng and Wang, Bimei and Wu, Yitao and Zhang, Wencan and Peng, Hong and Liu, Jizhao and Hu, Bin and Tian, Qi and Chua, Tat-Seng},
  journal = {arXiv preprint arXiv:2609.22135},
  year = {2026},
  doi = {10.48550/arXiv.2609.22135},
  url = {https://arxiv.org/abs/2609.22135}
}

@article{affectomni,
  title = {{AffectOmni}: {RL}-Verifiable People-Centric Grounded Affective Reasoning for Social and Art-Related Scenes},
  author = {Wang, Yibo and Yang, Rui and Dang, Jisheng and Wang, Bimei and Wu, Yitao and Cao, Pengfei and Zhang, Wencan and Peng, Hong and Hu, Bin and Chua, Tat-Seng},
  journal = {arXiv preprint arXiv:2608.26193},
  year = {2026},
  doi = {10.48550/arXiv.2608.26193},
  url = {https://arxiv.org/abs/2608.26193}
}

@article{dualaffect,
  title = {{DualAffect}: Dual-Path Paralinguistic Integration for Generative Audiovisual Emotion Understanding},
  author = {Wang, Yibo and Dang, Jisheng and Wang, Bimei and Liu, Junhong and Hou, Jiongpei and Zhao, Jingwen and Ma, Wenjun and Peng, Hong and Hu, Bin and Tian, Qi and Chua, Tat-Seng},
  journal = {arXiv preprint arXiv:2610.18073},
  year = {2026},
  doi = {10.48550/arXiv.2610.18073},
  url = {https://arxiv.org/abs/2610.18073}
}

@article{evicast,
  title = {{EviCast}: Forecasting Retrieval Gains Through Shared Response Calibration},
  author = {Wang, Yibo and Dang, Jisheng and Wang, Bimei and Hou, Jiongpei and Zhao, Jingwen and Ma, Wenjun and Shen, Fei and Li, Juncheng and Wang, Meng and Tian, Qi and Hu, Bin and Chua, Tat-Seng},
  journal = {arXiv preprint arXiv:2611.02387},
  year = {2026},
  doi = {10.48550/arXiv.2611.02387},
  url = {https://arxiv.org/abs/2611.02387}
}

@inproceedings{song2020mpnet,
  author = {Kaitao Song and Xu Tan and Tao Qin and Jianfeng Lu and Tie-Yan Liu},
  title = {{MPNet}: Masked and Permuted Pre-training for Language Understanding},
  booktitle = {Advances in Neural Information Processing Systems},
  volume = {33},
  pages = {16857--16867},
  year = {2020}
}

@inproceedings{hu2022lora,
  author = {Edward J. Hu and Yelong Shen and Phillip Wallis and Zeyuan Allen-Zhu and Yuanzhi Li and Shean Wang and Lu Wang and Weizhu Chen},
  title = {{LoRA}: Low-Rank Adaptation of Large Language Models},
  booktitle = {International Conference on Learning Representations},
  year = {2022},
  url = {https://openreview.net/forum?id=nZeVKeeFYf9}
}

@misc{qwen2026qwen35,
  author = {{Qwen Team}},
  title = {{Qwen3.5-9B} Model Card},
  year = {2026},
  url = {https://huggingface.co/Qwen/Qwen3.5-9B}
}

@article{shi2026cpsdd,
  author = {Yuanchen Shi and Longyin Zhang and Maodong Li and Yibin Zheng and Xiuhong Wang and Fang Kong},
  title = {Simulating Human-Like Counseling: A Path- and Scenario-Guided Framework for Psychological Support Dialogue},
  journal = {Proceedings of the AAAI Conference on Artificial Intelligence},
  volume = {40},
  number = {21},
  pages = {17688--17696},
  year = {2026},
  doi = {10.1609/aaai.v40i21.38825}
}

@article{chen2025psyinsight,
  author = {Keqi Chen and Zekai Sun and Yuhua Wen and Huijun Lian and Yingming Gao and Ya Li},
  title = {{Psy-Insight}: Explainable Multi-turn Bilingual Dataset for Mental Health Counseling},
  journal = {arXiv preprint arXiv:2503.03607},
  year = {2025},
  doi = {10.48550/arXiv.2503.03607},
  url = {https://arxiv.org/abs/2503.03607}
}

@inproceedings{xie-etal-2025-psydt,
  author = {Haojie Xie and Yirong Chen and Xiaofen Xing and Jingkai Lin and Xiangmin Xu},
  title = {{PsyDT}: Using {LLM}s to Construct the Digital Twin of Psychological Counselor with Personalized Counseling Style for Psychological Counseling},
  booktitle = {Proceedings of the 63rd Annual Meeting of the Association for Computational Linguistics (Volume 1: Long Papers)},
  publisher = {Association for Computational Linguistics},
  pages = {1081--1115},
  year = {2025},
  doi = {10.18653/v1/2025.acl-long.55}
}

@article{dai2021context,
  author = {Zhijun Dai and Heng Zhou and Qingfang Ba and Yang Zhou and Lifeng Wang and Guochen Li},
  title = {Improving depression prediction using a novel feature selection algorithm coupled with context-aware analysis},
  journal = {Journal of Affective Disorders},
  volume = {295},
  pages = {1040--1048},
  year = {2021},
  doi = {10.1016/j.jad.2021.09.001}
}

@inproceedings{sun2017rf,
  author = {Bo Sun and Yinghui Zhang and Jun He and Lejun Yu and Qihua Xu and Dongliang Li and Zhaoying Wang},
  title = {A Random Forest Regression Method With Selected-Text Feature For Depression Assessment},
  booktitle = {Proceedings of the 7th Annual Workshop on Audio/Visual Emotion Challenge},
  pages = {61--68},
  year = {2017},
  doi = {10.1145/3133944.3133951}
}

@article{lau2023dual,
  author = {Clinton Lau and Xiaodan Zhu and Wai-Yip Chan},
  title = {Automatic depression severity assessment with deep learning using parameter-efficient tuning},
  journal = {Frontiers in Psychiatry},
  volume = {14},
  pages = {1160291},
  year = {2023},
  doi = {10.3389/fpsyt.2023.1160291}
}

@article{milintsevich2023symptom,
  author = {Kirill Milintsevich and Kairit Sirts and Ga{\"e}l Dias},
  title = {Towards automatic text-based estimation of depression through symptom prediction},
  journal = {Brain Informatics},
  volume = {10},
  number = {1},
  pages = {4},
  year = {2023},
  doi = {10.1186/s40708-023-00185-9}
}

@inproceedings{milintsevich2024lexicon,
  author = {Kirill Milintsevich and Ga{\"e}l Dias and Kairit Sirts},
  title = {Evaluating Lexicon Incorporation for Depression Symptom Estimation},
  booktitle = {Proceedings of the 6th Clinical Natural Language Processing Workshop},
  publisher = {Association for Computational Linguistics},
  pages = {322--328},
  year = {2024},
  doi = {10.18653/v1/2024.clinicalnlp-1.28}
}

@inproceedings{agarwal2024baseline,
  author = {Navneet Agarwal and Kirill Milintsevich and Lucie Metivier and Maud Rotharmel and Ga{\"e}l Dias and Sonia Dollfus},
  title = {Analyzing Symptom-based Depression Level Estimation through the Prism of Psychiatric Expertise},
  booktitle = {Proceedings of the 2024 Joint International Conference on Computational Linguistics, Language Resources and Evaluation},
  publisher = {ELRA and ICCL},
  pages = {974--983},
  year = {2024},
  url = {https://aclanthology.org/2024.lrec-main.87/}
}

@inproceedings{na-2024-cbt,
  author = {Hongbin Na},
  title = {{CBT-LLM}: A Chinese Large Language Model for Cognitive Behavioral Therapy-based Mental Health Question Answering},
  booktitle = {Proceedings of the 2024 Joint International Conference on Computational Linguistics, Language Resources and Evaluation ({LREC-COLING} 2024)},
  publisher = {ELRA and ICCL},
  pages = {2930--2940},
  year = {2024},
  url = {https://aclanthology.org/2024.lrec-main.261/}
}

@misc{alibabacloudqwenmax,
  author = {{Alibaba Cloud}},
  title = {{Qwen-Max}},
  note = {Alibaba Cloud Model Studio, accessed Nov. 9, 2026},
  url = {https://help.aliyun.com/en/model-studio/qwen-max}
}

@misc{deepmind2026gemini35flash,
  author = {{Google DeepMind}},
  title = {{Gemini 3.5 Flash} Model Card},
  year = {2026},
  month = may,
  url = {https://deepmind.google/models/model-cards/gemini-3-5-flash/}
}

@misc{zai2026glm53flash,
  author = {{Z.ai}},
  title = {{GLM-5.3-Flash} Model Card},
  year = {2026},
  month = aug,
  url = {https://huggingface.co/zai-org/GLM-5.3-Flash}
}

@article{deepseek2026v4,
  author = {{DeepSeek-AI} and Anyi Xu and Bangcai Lin and Bing Xue and Bingxuan Wang and Bingzheng Xu and others},
  title = {{DeepSeek-V4}: Towards Highly Efficient Million-Token Context Intelligence},
  journal = {arXiv preprint arXiv:2606.19348},
  year = {2026},
  url = {https://arxiv.org/abs/2606.19348}
}

\raggedbottom
\makeatletter
\def\@IEEEBIOskipN{0.9\baselineskip}
\expandafter\patchcmd\csname\string\IEEEbiography\endcsname
  {\vskip \@IEEEBIOskipN plus 1fil minus 0\baselineskip}
  {\vskip \@IEEEBIOskipN}
  {}{\PackageError{AIDA}{Unable to set biography spacing}{Check the IEEEtran class version.}}
\makeatother
\Needspace{12\baselineskip}
\section*{Author Biographies}

\begin{IEEEbiography}[{\includegraphics[width=1in,height=1.25in,clip,keepaspectratio]{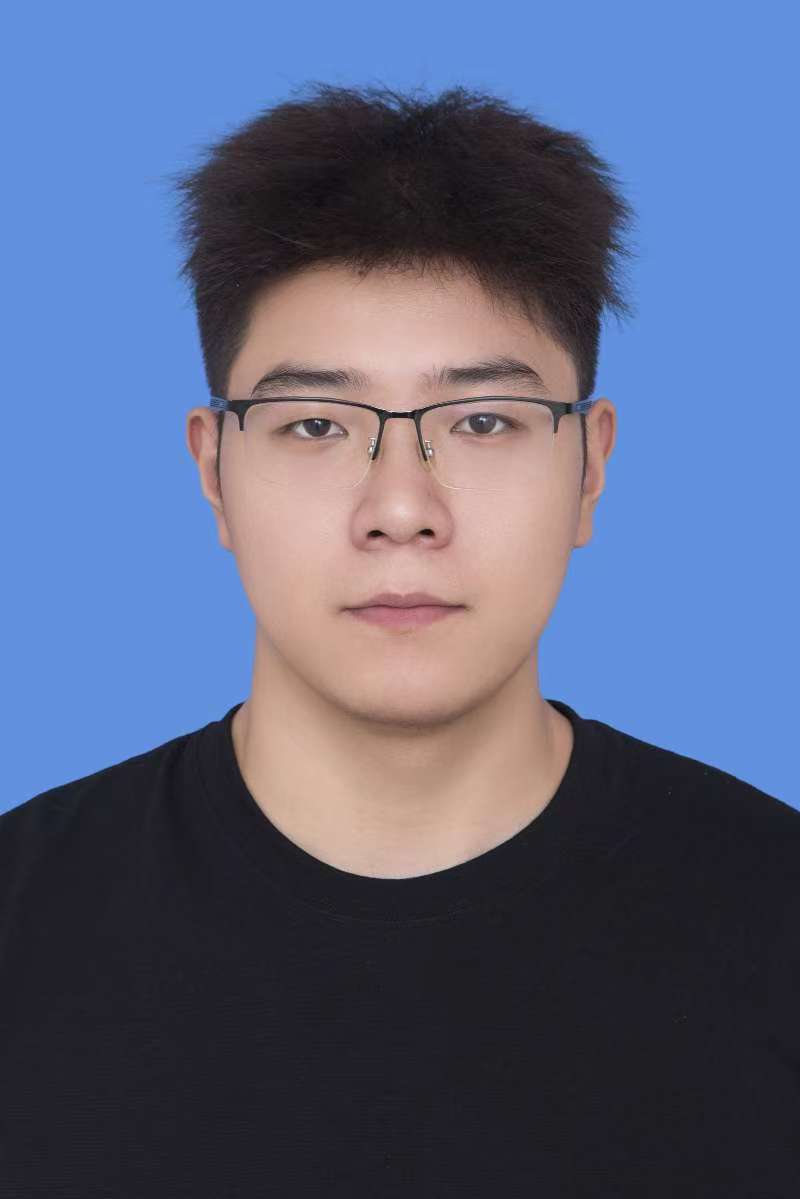}}]{Yibo Wang}
is currently pursuing the M.S. degree at the Gansu Provincial Key Laboratory of Wearable Computing, School of Information Science and Engineering, Lanzhou University, Lanzhou, China. He received the B.S. degree from Dalian University of Technology, Dalian, China. His research interests include multimodal large language models, affective computing, and reinforcement learning.
\end{IEEEbiography}

\Needspace{25\baselineskip}
\begin{IEEEbiography}[{\includegraphics[width=1in,height=1.25in,clip,keepaspectratio]{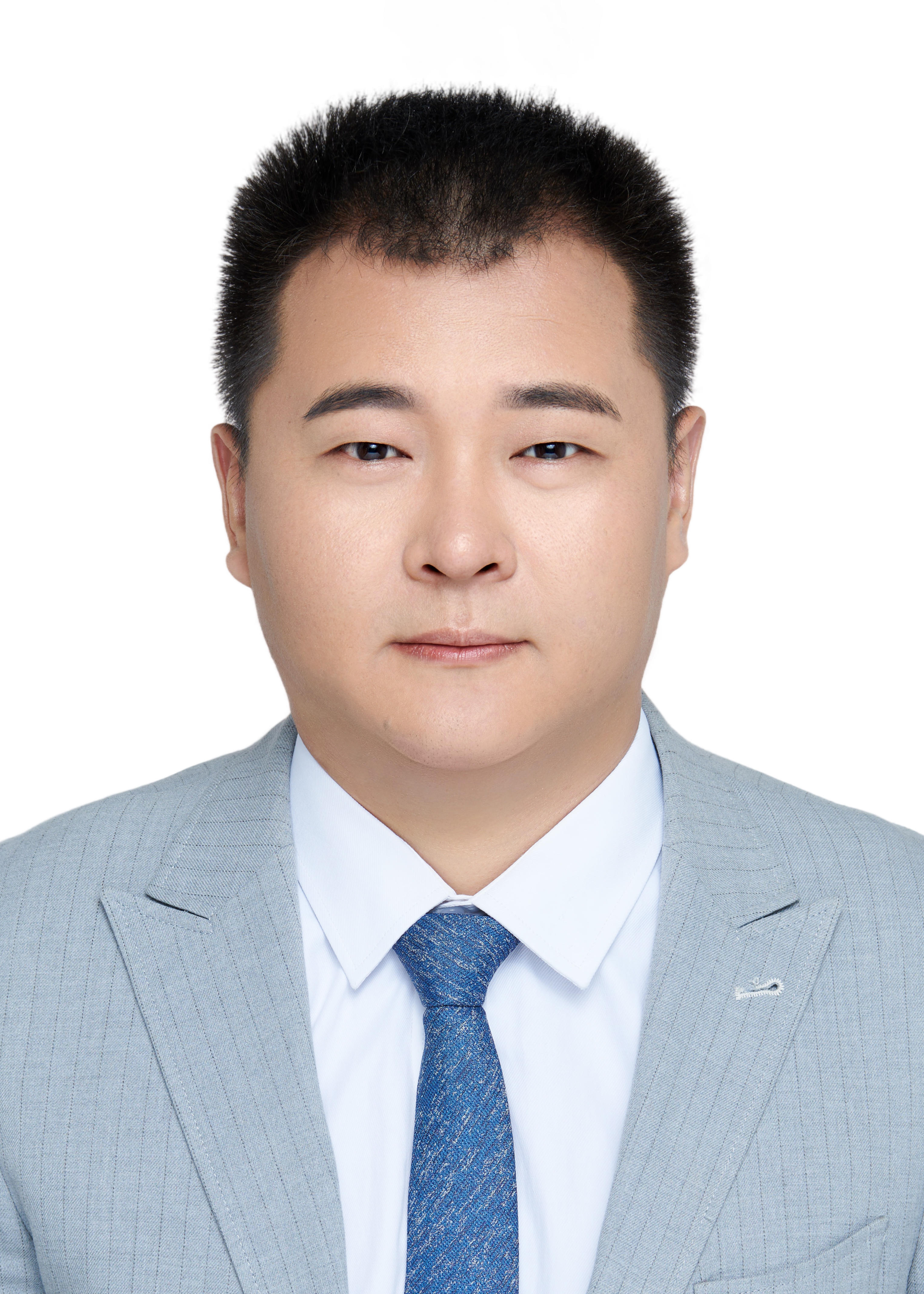}}]{Jisheng Dang}
received the Ph.D. degree from Sun Yat-sen University, China, advised by Prof. Jianhuang Lai and Prof. Huicheng Zheng. He worked as a research fellow at the NExT++ laboratory of the National University of Singapore, advised by Prof. Tat-Seng Chua. He is now a tenured associate professor at the School of Information Science and Engineering, Lanzhou University. His research interests include multimodal learning, video understanding, and embodied intelligence. He has published several papers as the first author or corresponding author in major journals and conferences including IEEE TPAMI/TIP/TNNLS/TITS/IJCAI/AAAI/ICLR/NeurIPS/PR.
\end{IEEEbiography}

\Needspace{18\baselineskip}
\begin{IEEEbiography}[{\includegraphics[width=1in,height=1.25in,clip,keepaspectratio]{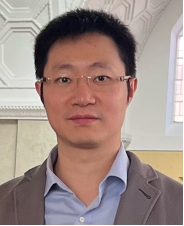}}]{Wei-Shi Zheng}
is a full Professor with Sun Yat-sen University. His research interests include person association, activity understanding, AI robotics learning, and related weakly supervised, unsupervised, and continuous learning algorithms. He has published more than 200 papers, including over 150 in leading journals (TPAMI, IJCV, SIGGRAPH, TIP) and top conferences (ICCV, CVPR, ECCV, NeurIPS). He has served as Area Chair for ICCV, CVPR, ECCV, BMVC, and NeurIPS. He is a Cheung Kong Scholar Distinguished Professor, recipient of the NSFC Excellent Young Scientists Fund, a Fellow of IAPR, and recipient of the Royal Society Newton Advanced Fellowship (UK). He is an Associate Editor and editorial board member of IEEE TPAMI, Artificial Intelligence Journal, and Pattern Recognition.
\end{IEEEbiography}

\begin{IEEEbiography}[{\includegraphics[width=1in,height=1.25in,clip,keepaspectratio]{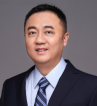}}]{Qi Tian (Fellow, IEEE)}
received the Ph.D. degree in ECE from the University of Illinois at Urbana-Champaign, Champaign, IL, USA, in 2002. He is currently the Chief Scientist of Huawei Terminal BG. He was the Chief Scientist in computer vision with Huawei Noah's Ark Laboratory from 2018 to 2020. Before he joined Huawei, he was a Full Professor with the Department of Computer Science, The University of Texas at San Antonio, San Antonio, TX, USA, from 2002 to 2019. He was listed in the top ten of the 2016 Most Influential Scholars in Multimedia by Aminer.org. He is an IEEE Fellow (Class 2016) and an Academician of the International Eurasian Academy of Sciences (elected in 2021), with 117,426 citations on Google Scholar.
\end{IEEEbiography}

\begin{IEEEbiography}[{\includegraphics[width=1in,height=1.25in,clip,keepaspectratio]{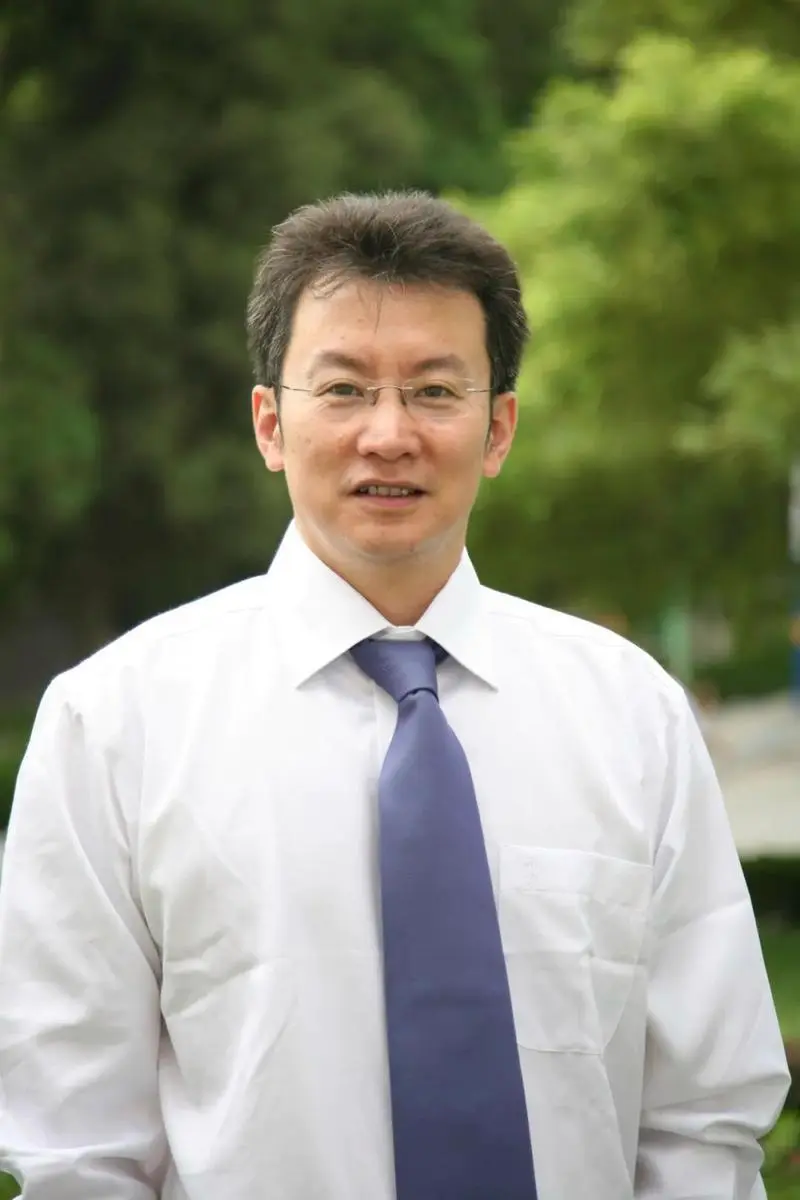}}]{Bin Hu (Fellow, IEEE)}
received the Ph.D. degree in computer science from the Institute of Computing Technology, Chinese Academy of Sciences, China, in 1998. Since 2008, he has been a Professor and Dean of the School of Information Science and Engineering, Lanzhou University. He has also held a guest professorship at ETH Zurich. He serves as Editor-in-Chief of IEEE Transactions on Computational Social Systems and is a Fellow of IET and AAIA. His research interests include pervasive computing, computational psychophysiology, data modeling, and artificial intelligence.
\end{IEEEbiography}

\end{document}